\pdfoutput=1
\newif\ifanonymous
\anonymousfalse
\documentclass[10pt,journal]{IEEEtran}
\usepackage{amsmath,amssymb,amsfonts}
\usepackage{graphicx}
\usepackage{booktabs}
\usepackage{multirow}
\usepackage[table]{xcolor}
\usepackage{microtype}
\usepackage[hidelinks,pdfauthor={Yangfan Xu, Jun Mao, Tianci Liu, Xiaofeng He, Wenqi Wu, and Lilian Zhang}]{hyperref}

\renewcommand{\arraystretch}{0.92}
\newcommand{\R}{\mathbb{R}}

\newcommand{\Exp}{\operatorname{Exp}}
\newcommand{\Log}{\operatorname{Log}}
\newcommand{\vect}[1]{\boldsymbol{#1}}
\newcommand{\rev}[1]{#1}

\title{PhysVIO: Embedding Explicit Navigation Dynamics\\into Recurrent Visual--Inertial Odometry}
\ifanonymous
\author{Anonymous Authors}
\else
\author{Yangfan Xu, Jun Mao, Tianci Liu, Xiaofeng He, Wenqi Wu, and Lilian Zhang%
\thanks{Yangfan Xu, Jun Mao, Tianci Liu, Xiaofeng He, Wenqi Wu, and Lilian Zhang are with the College of Intelligence Science and Technology, National University of Defense Technology, Changsha 410073, China (e-mail: xuyangfan23@nudt.edu.cn).}%
\thanks{Corresponding author: Lilian Zhang.}}
\fi

\begin{document}
\maketitle

\begin{abstract}
Visual--inertial odometry (VIO) fuses two-view visual geometry with inherently stateful inertial kinematics governed by velocity, gravity, and sensor biases. Existing learned VIOs compress temporal history into unstructured latent vectors, causing correlated long-horizon drift, visual dominance with weak inertial participation, and heavy backbones. We present PhysVIO, a compact recurrent estimator embedding on-manifold inertial kinematics directly inside every recurrent transition. Alongside latent context, PhysVIO maintains an explicit 12-D navigation posterior (velocity, gravity, and gyro/accel biases), relieving the backbone from learning $\mathrm{SO}(3)$ transport and integration from scratch while easing optimization and reducing model capacity. At each step, the posterior conditions physics-guided inertial inference, inverse-variance weighting fuses translations under raw-gyro anchoring, and midpoint propagation with bounded innovation gating guides final pose refinement. Across driving, aerial, RGB/thermal, and urban benchmarks, PhysVIO achieves state-of-the-art accuracy and degradation resilience with the smallest parameter footprint.
\end{abstract}

\begin{IEEEkeywords}
Visual--inertial odometry, learning-based state estimation, recurrent neural networks, inertial navigation, sensor fusion.
\end{IEEEkeywords}

\begin{figure*}[!t]
\centering
\includegraphics[width=0.80\textwidth]{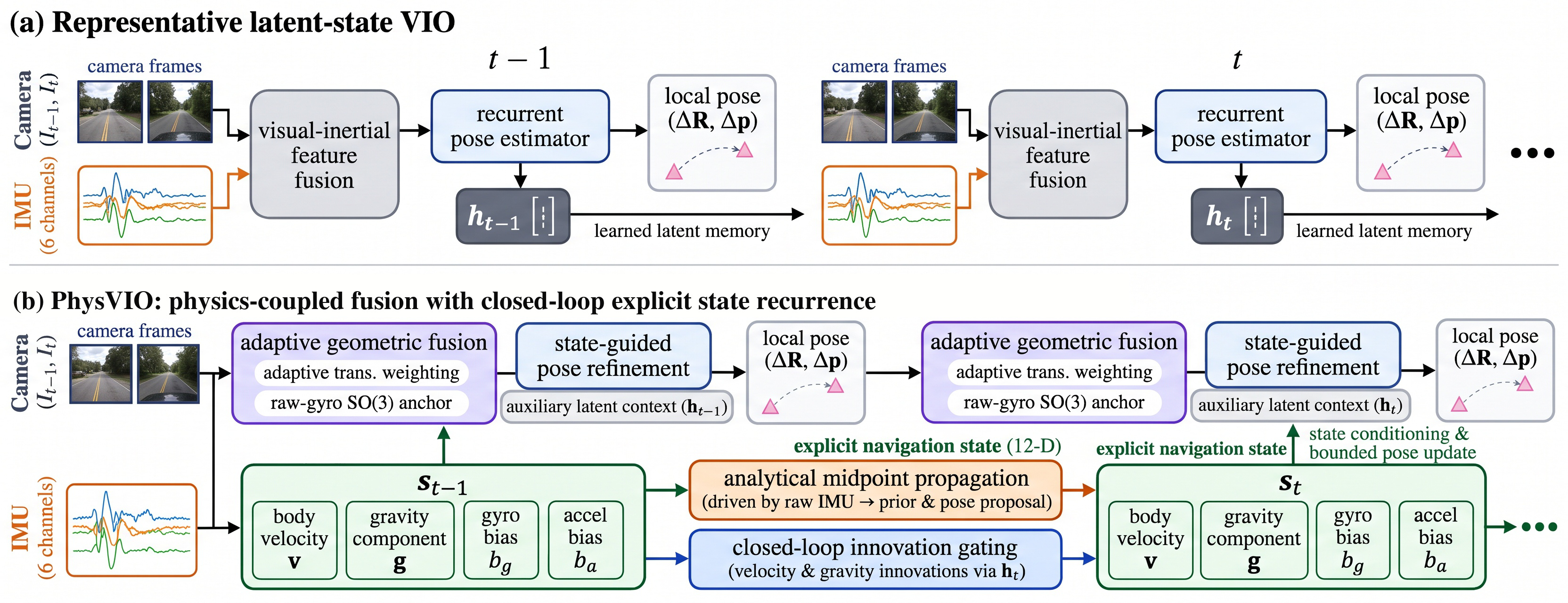}
\caption{Temporal information transfer in learned VIO. (a) A latent-state architecture passes only an unstructured hidden vector $\vect h_t$ across pose estimates. (b) PhysVIO pairs auxiliary latent context $\vect h_t$ with a 12-D explicit navigation posterior $\vect s_t=[\vect v_t;\vect g_t;\vect b_{g,t};\vect b_{a,t}]$ that conditions inertial inference within adaptive geometric fusion, advances through analytical midpoint propagation and closed-loop innovation gating, and guides bounded pose refinement (full transition in Fig.~\ref{fig:framework} and Section~\ref{sec:method-overview}).}
\label{fig:index}
\end{figure*}

\section{Introduction}
Visual--inertial odometry (VIO) has been widely adopted for continuous ego-motion estimation across autonomous driving, micro aerial vehicles (MAVs), and mobile robotics \cite{cadena2016robustslam,forster2017svo,sun2018fastvio}. Classical model-based VIO frameworks—ranging from multi-state constraint Kalman filters \cite{mourikis2007msckf} to keyframe-based nonlinear optimization \cite{leutenegger2015keyframe,qin2018vinsmono,campos2021orbslam3}—achieve high geometric accuracy in well-textured static scenes. However, these pipelines rely heavily on robust front-end feature tracking, precise camera--IMU calibration, and reliable visual--inertial initialization, making them vulnerable to motion blur, low-light darkness, low-gradient thermal imagery, and dense dynamic traffic. Consequently, recent research has shifted toward learning-based VIO, demonstrating improved resilience under visually degraded conditions \cite{clark2017vinet,chen2019selective,almalioglu2022selfvio}.

Although ego-motion can be inferred from both visual cues (such as optical flow and two-view correspondences) and inertial measurements, their underlying geometric and physical foundations are fundamentally distinct. Relative camera motion can be computed directly from two consecutive images through multi-view geometry (up to scale); accordingly, many learning-based visual odometry (VO) methods estimate frame-to-frame motion directly from image pairs or short visual snippets \cite{wang2017deepvo,weiBotvioRepository}. In contrast, inertial motion estimation is inherently stateful and history-dependent: raw specific force alone cannot determine metric displacement without knowing the preceding body velocity, separating gravity from linear acceleration, and compensating for slowly varying gyroscope and accelerometer biases—all of which evolve continuously on $\mathrm{SO}(3)\times\mathbb{R}^3$ \cite{forster2017manifold}. Because open-loop double integration of noisy acceleration causes errors to grow quadratically, learning-based inertial odometry frameworks such as IONet \cite{chen2018ionet} adopt recurrent neural networks (e.g., LSTM) to accumulate temporal motion history inside hidden states.

Because the inertial component requires temporal memory, most existing learning-based VIO architectures likewise employ recurrent networks that compress cross-interval history into unstructured hidden vectors \cite{clark2017vinet,chen2019selective,kurt2024vift,zheng2026wormvio}. However, combining high-dimensional visual streams with noisy inertial measurements via black-box feature fusion and implicit latent recurrence exposes two closely coupled limitations. First, leaving velocity, gravity, and sensor biases—and the physical laws governing their $\mathrm{SO}(3)$ transport and integration—implicit inside generic hidden features forces a pose-regression loss to learn kinematic continuity indirectly, causing errors to correlate and accumulate over long trajectories. Second, prior analyses of neural visual--inertial fusion have highlighted severe modality imbalance and weak inertial participation: naive feature-level concatenation tends to over-rely on rich visual appearance during training while under-exploiting inertial dynamics, motivating selective sensor masking \cite{chen2019selective}, adaptive visual modality selection \cite{yang2022efficient}, and dedicated learned inertial bias or displacement models \cite{liu2020tlio,buchanan2023deepbias}. While hybrid estimators introduce partial physical structure—such as inertial bias updates in DeepVIO \cite{han2019deepvio} or an external stochastic-cloning EKF in TLIO \cite{liu2020tlio}—they still leave a gap between explicit analytical state propagation and learned inertial inference inside the recurrent transition itself.

To bridge this gap, we formulate Physics-Coupled Visual--Inertial Odometry (PhysVIO), which embeds classical on-manifold inertial kinematics directly inside every recurrent transition by pairing auxiliary latent temporal context with a full-element 12-D explicit navigation posterior tracking body velocity, gravity, and gyroscope/accelerometer biases (Fig.~\ref{fig:index}). Rather than compressing all temporal history into an opaque hidden vector or letting visual features dominate fusion, PhysVIO uses the inherited navigation posterior at every step to condition physics-assisted inertial neural inference—guided by a coarse physics-integrated proposal and anchored to raw-gyroscope orientation preintegration—while combining visual and inertial translations via inverse-variance precision weighting. In parallel, the explicit navigation state advances through midpoint discrete-time inertial propagation and bounded closed-loop innovation gating, and the updated posterior together with the discrepancy between propagated and temporally refined poses guides final bounded pose refinement. Crucially, making these cross-interval navigation quantities and their physical evolution explicit relieves the neural backbone from learning $\mathrm{SO}(3)$ transport and inertial integration implicitly from scratch, substantially easing optimization difficulty while sharply reducing model capacity requirements (6.17\,M active parameters, the smallest footprint among compared learned VIO baselines). Because each step processes only the current image pair, its completed IMU interval, and fixed-dimensional recurrent variables, PhysVIO operates continuously with constant memory without storing past observations.

The main technical contributions are as follows:
\begin{itemize}
\item \textbf{Full-element explicit visual--inertial navigation memory.} To overcome the unstructured drift and temporal error correlation of black-box latent recurrent states, we pair latent GRU context with \rev{a full-element explicit navigation posterior tracking body velocity, gravity, and gyroscope/accelerometer biases}. Updated via exact midpoint inertial propagation and bounded closed-loop velocity/gravity innovation gating, all physical navigation quantities become first-class, inspectable recurrent variables rather than implicit features.
\item \textbf{Physics-assisted, posterior-conditioned inertial neural inference.} To overcome open-loop IMU regression drift and multi-branch rotation cancellation over long routes, we condition the learned inertial motion head directly on the preceding navigation posterior and fuse it with a physically guided integration proposal—using learned accelerometer and visual-residual gravity compensation, pose-derived velocity feedback, trapezoidal velocity-increment integration, and raw-gyroscope midpoint $\mathrm{SO}(3)$ preintegration—while keeping orientation anchored to the raw-gyroscope prior.
\item \textbf{A unified learning-based visual--inertial coupling architecture.} Rather than loosely concatenating visual and inertial features or delegating state estimation to an external filter, we introduce a cohesive end-to-end visual--inertial combination paradigm that integrates geometrically antisymmetric bidirectional visual motion estimation, learned-uncertainty precision-weighted translation fusion with raw-gyroscope $\mathrm{SO}(3)$ anchoring, and propagation-coupled closed-loop pose refinement driven by the updated navigation posterior and propagated-pose discrepancy within a single fixed-memory streaming estimator.
\end{itemize}

We evaluate PhysVIO across held-out public benchmarks, controlled mechanistic ablations, and real-world deployment tests. KITTI and EuRoC measure trajectory accuracy across ground and aerial motion, while RGB and thermal experiments on VIVID++ and M2DGR evaluate performance across sensing modalities and low-light regimes. Under matched parameter budgets, recurrent-representation ablations compare explicit navigation memory against latent alternatives, $2\times2$ pathway ablations isolate posterior conditioning and physical propagation, physical-state audits verify internal velocity, gravity, attitude, and bias fidelity, and controlled IMU white-noise, blur, and camera-blackout stress tests probe resilience under sensor degradation. With only 6.17\,M active parameters (the smallest footprint among compared learned VIO models) and steady-state CUDA Graph throughput of 376\,updates/s on an RTX 3090 and 59.5\,updates/s on a 30\,W Jetson AGX Orin, PhysVIO achieves state-of-the-art accuracy across KITTI, EuRoC, VIVID++, M2DGR, and our self-collected 2.3\,km real-world \rev{CS-VIO} urban driving sequence, while sustaining 100\% continuous tracking under extreme IMU noise and camera blackouts where classical VIO loses tracking.

\section{Related Work}
\subsection{Explicit state in classical visual--inertial estimation}
Classical VIO estimators maintain explicit navigation states governed by analytical propagation and measurement models. The MSCKF enforces multi-view geometric constraints across sliding camera poses within an EKF \cite{mourikis2007msckf}, whereas keyframe-based nonlinear optimization and on-manifold preintegration couple visual residuals tightly with inertial dynamics \cite{leutenegger2015keyframe,forster2017manifold}. Systems such as VINS-Mono \cite{qin2018vinsmono}, Basalt \cite{usenko2019basalt}, ORB-SLAM3 \cite{campos2021orbslam3}, OpenVINS \cite{geneva2020openvins}, and DM-VIO \cite{vonstumberg2022dmvio} pair these state formulations with online initialization, delayed marginalization, calibration, and mapping, while robocentric \cite{huai2018robocentric}, equivariant \cite{vangoor2023eqvio}, consistent parallel estimation \cite{huai2024consistent}, and structural \cite{zou2019structvio} formulations further exploit local frames, system symmetries, estimator consistency, and scene geometry. Reliable state estimation also depends on initialization and self-calibration, whose observability and degenerate motions have been analyzed extensively \cite{huang2020initialization,huai2022observability,yang2023selfcalibration}. PhysVIO brings this explicit state organization directly into a learned recurrent transition: the navigation posterior conditions inertial inference and evolves through physical propagation and learned correction in the calibrated local frame.

\subsection{Temporal representations in learned odometry}
\begin{table*}[t]
\centering
\scriptsize
\caption{Architectural comparison of explicit-state coupling across hybrid inertial and visual--inertial estimators (defining \textbf{H1} and \textbf{H2}).}
\label{tab:related-work-comparison}
\setlength{\tabcolsep}{4pt}
\renewcommand{\arraystretch}{0.95}
\begin{tabular*}{\textwidth}{@{\extracolsep{\fill}}p{0.11\textwidth}p{0.21\textwidth}p{0.20\textwidth}p{0.22\textwidth}p{0.21\textwidth}@{}}
\toprule
Method & State read by learned module & Quantities propagated analytically & Where visual info enters update & How updated state shapes next interval \\
\midrule
DeepVIO \cite{han2019deepvio} &
Image pair, raw IMU window, and implicit LSTM hidden state (no explicit velocity/gravity posterior input). &
IMU preintegration computes relative motion increments and bias updates for geometric/trajectory supervision. &
Jointly with IMU features inside visual--inertial fusion and LSTM pose/bias regression; geometric self-supervision. &
Implicit LSTM hidden state and updated IMU biases carry forward; velocity and gravity do not condition next learned IMU inference. \\
\addlinespace[3pt]
TLIO \cite{liu2020tlio} &
Gravity-aligned raw IMU window only (no visual input; no filter velocity or bias posterior fed back). &
External stochastic-cloning EKF propagates full strapdown state $(R,\vect v,\vect p,\vect b_g,\vect b_a)$ from IMU. &
None (inertial-only; learned 3-D displacement and covariance act as EKF measurement updates). &
Updated EKF state initializes the next analytical EKF propagation, but does not condition the learned displacement network. \\
\addlinespace[3pt]
\rowcolor{blue!6}
\textbf{PhysVIO (Ours)} &
Preceding explicit 12-D navigation posterior $\vect s_{t-1}=[\vect v;\vect g;\vect b_g;\vect b_a]$ directly conditions learned IMU head (\textbf{H1 / Switch A1}), alongside 384-D GRU $\vect h_t$. &
In-network differentiable midpoint kinematics (Eq.~\eqref{eq:physical-propagation}, \textbf{H2 / Switch B1}) propagates $(R,\vect v,\vect p)$ to prior $\vect s_t^-$ and pose proposal $\vect\xi_t^p$; raw gyro anchors $R_t^i$. &
(i) Adaptive translation fusion, (ii) visual--inertial context $\vect c_t$ into GRU $\vect h_t$, and (iii) via $\vect h_t,\vect t_t^r$ into closed-loop gates ($\vect K_v,k_g$), $H_s$, and final pose head $H_n$. &
Updated posterior $\vect s_t$ directly conditions both next learned IMU inference (\textbf{A1}) and next analytical midpoint propagation (\textbf{B1}); separate Path-A feedback initializes velocity/gravity integration. \\
\bottomrule
\end{tabular*}
\end{table*}

Early learning-based odometry systems modeled motion via sequence-to-sequence recurrence, including VINet \cite{clark2017vinet} for VIO and DeepVO \cite{wang2017deepvo} for visual odometry. Subsequent work explored selective sensor fusion \cite{chen2019selective}, self-supervised visual--inertial motion and depth learning \cite{almalioglu2022selfvio}, inertial bias updates with geometric self-supervision in DeepVIO \cite{han2019deepvio}, and the self-supervised visual--inertial transformer architecture BotVIO \cite{weiBotvioRepository}, whose compact spatial backbone delivers strong cross-scene generalization and high-accuracy motion representations at low computational cost. Hybrid estimators bridge learned front ends and classical filtering or factor graphs: TLIO supplies learned inertial displacements and uncertainties to a stochastic-cloning EKF \cite{liu2020tlio}, learned gyroscope denoising improves open-loop attitude integration \cite{brossard2020denoising}, Buchanan \textit{et al.} infer IMU bias dynamics inside a factor-graph VIO estimator \cite{buchanan2023deepbias}, Cioffi \textit{et al.} couple learned inertial odometry with model-based filtering for agile drone racing \cite{cioffi2023learned}, AirIO enhances inertial feature observability for learned inertial odometry \cite{qiu2025airio}, and SRVIO integrates learned modules into a geometric pipeline for dynamic scenes and loop closure \cite{samadzadeh2023srvio}. Rather than delegating explicit state evolution to an external filter or carrying velocity and gravity only implicitly in hidden features, PhysVIO embeds an explicit closed-loop navigation recurrence inside the learned transition itself. Table~\ref{tab:related-work-comparison} contrasts this coupling against DeepVIO and TLIO along four architectural axes and frames two testable hypotheses directly evaluated by our $2\times2$ pathway ablation (Table~\ref{tab:kitti-ablations}(b)): (\textbf{H1}) conditioning learned inertial motion inference on the preceding explicit navigation posterior (Switch~A) provides gains beyond latent GRU recurrence alone, and (\textbf{H2}) coupling differentiable analytical midpoint propagation and its pose proposal directly into the learned state/pose update (Switch~B) is essential alongside posterior conditioning.

\subsection{Odometry for practical robot operation}
Field deployment demands both computational efficiency and resilience to degraded sensing. Classical pipelines address speed and robustness through direct tracking in SVO \cite{forster2017svo}, lightweight stereo filtering in S-MSCKF \cite{sun2018fastvio}, event-based visual--inertial estimation for high-speed maneuvers \cite{lu2025eventvio}, and multi-sensor factor-graph fusion in VILENS \cite{wisth2023vilens}. For low-visibility environments, DeepTIO introduces thermal--inertial odometry with visual feature hallucination \cite{saputra2020deeptio}, and Self-TIO leverages a self-supervised 16-bit feature extractor and tracker for robust thermal--inertial navigation \cite{lee2025selftio}. PhysVIO targets practical deployment through fixed-memory interval-wise inference, native support for both RGB and thermal imagery, and inspectable explicit state pathways.

\subsection{Learned sensor weighting and physical structure}
Adaptive sensor weighting regulates how current measurements are combined, whereas state recurrence governs how past motion informs the present. Prior work addresses the former through selective fusion \cite{chen2019selective}, learned aleatoric uncertainty \cite{kendall2017uncertainties,kendall2018multi}, and geometric pose-uncertainty fusion \cite{barfoot2014uncertainty}. In PhysVIO, learned confidence scores produce adaptive translation weights whose fused output feeds temporal refinement and navigation-state correction, separating instantaneous sensor weighting from multi-interval physical state evolution.

\section{Method}
\begin{figure*}[!t]
\centering
\includegraphics[width=0.93\textwidth]{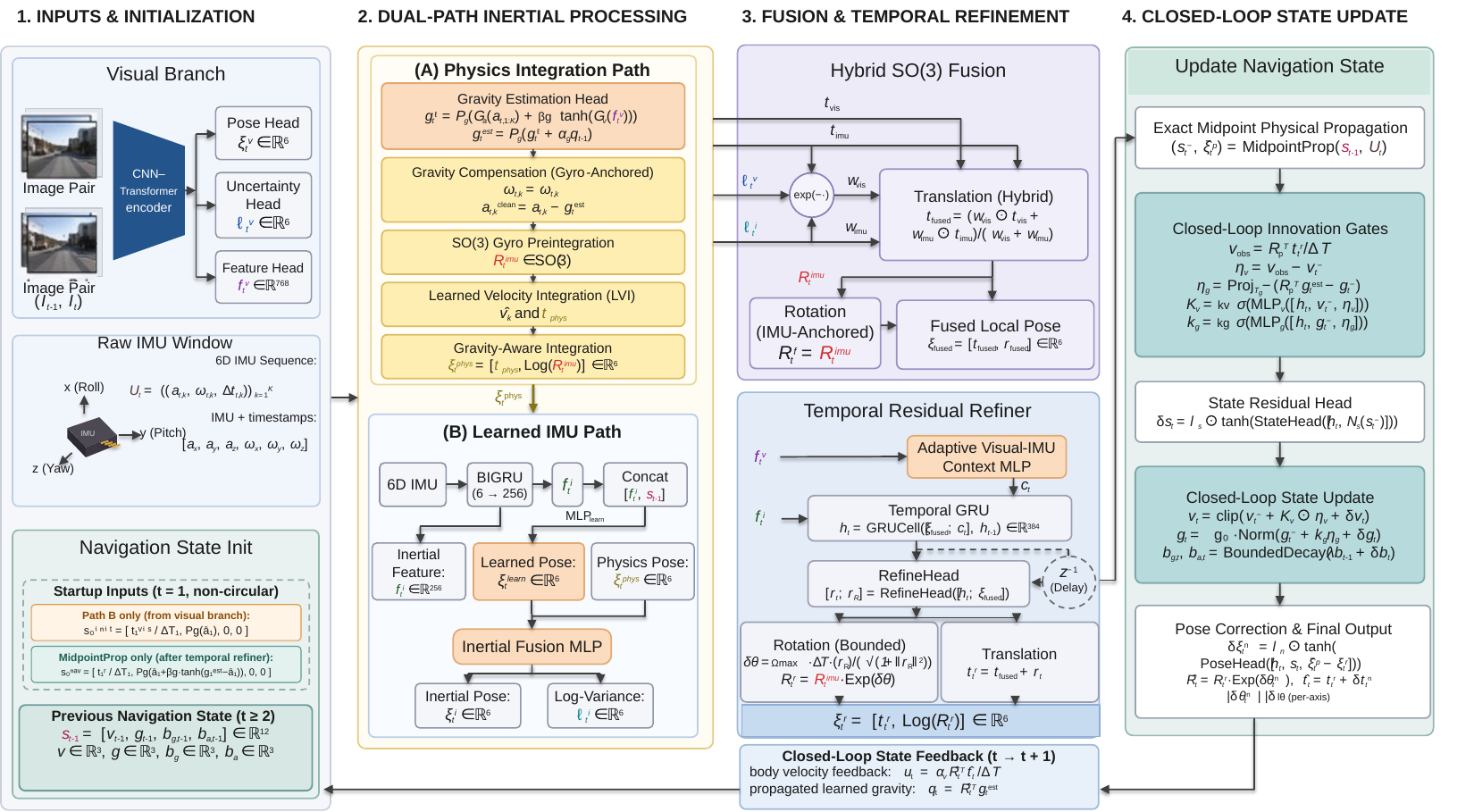}
\caption{Schematic architecture of PhysVIO. Column~1 extracts visual pose, fusion scores ($\vect\ell_t^{\rm vis}$), and features (Section~\ref{sec:visual-encoder}) alongside IMU windows and state initialization (Section~\ref{sec:navigation-update}). Column~2 combines gyro-anchored physics integration (Path~A) with posterior-conditioned inertial regression (Path~B). Column~3 performs precision-weighted translation fusion and bounded temporal $\mathrm{SO}(3)$ refinement. Column~4 advances the 12-D navigation posterior via midpoint propagation, closed-loop innovation gating, bounded-decay bias updates, and final pose correction, returning $(\vect s_t,\vect u_t,\vect q_t)$ to step $t+1$.}
\label{fig:framework}
\end{figure*}

This section presents the mathematical formulation and modular architecture of PhysVIO (Fig.~\ref{fig:framework}). Section~\ref{sec:method-overview} establishes the local body-frame inertial kinematic formulation and the resulting architectural principles. Following the forward data flow of a single streaming interval, Sections~\ref{sec:visual-encoder}--\ref{sec:navigation-update} detail the geometrically consistent visual branch, dual-path posterior-conditioned inertial processor, precision-weighted translation fusion with bounded temporal refinement, and in-network closed-loop navigation predict--update cycle. Finally, Sections~\ref{sec:feedback}--\ref{sec:optimization} describe state feedback, online inference, and training objectives. Complete architectural dimensions and hyperparameter settings are provided in Section~\ref{sec:impl-details}.

\subsection{From Classical On-Manifold Preintegration to Network Design}\label{sec:method-overview}
Whereas two-view visual motion is directly governed by multi-view geometry, inertial motion estimation is inherently stateful. To avoid forcing a high-capacity black-box network to learn inertial integration and $\mathrm{SO}(3)$ transport implicitly—which complicates optimization and encourages visual dominance—we derive PhysVIO directly from the discrete-time mechanics of on-manifold IMU preintegration \cite{forster2017manifold}.

At camera interval $t$, the estimator receives an ordered image pair $(I_{t-1},I_t)$ and a timestamped inertial window
\begin{equation}
 U_t=\{(\vect a_{t,k},\vect\omega_{t,k},\Delta\tau_{t,k})\}_{k=1}^{K},
 \qquad \Delta T_t=\sum_{k=2}^{K}\Delta\tau_{t,k},
\label{eq:imu-window}
\end{equation}
where $\vect a_{t,k},\vect\omega_{t,k}\in\R^3$ are specific force and angular velocity expressed in the calibrated local body/camera frame, and $\Delta\tau_{t,k}$ denotes the sub-step duration between consecutive inertial samples. Let $\Delta R_{t-1,k}\in\mathrm{SO}(3)$ denote the rotation mapping vectors from the intermediate body frame at sample $k$ back to the interval-start body frame $b_{t-1}$ (so $\Delta R_{t-1,t}^\top$ transforms vectors from $b_{t-1}$ into the endpoint frame $b_t$). Under slowly varying gyroscope and accelerometer biases $(\vect b_{g,t-1},\vect b_{a,t-1})$, we form bias-compensated midpoint measurements $\bar{\vect\omega}_k=\tfrac12(\vect\omega_{t,k-1}+\vect\omega_{t,k})-\vect b_{g,t-1}$ and $\bar{\vect a}_k=\tfrac12(\vect a_{t,k-1}+\vect a_{t,k})-\vect b_{a,t-1}$. Starting from $(\Delta R_{t-1,1},\Delta\vect v_{t-1,1})=(I,\vect 0)$, midpoint discrete-time on-manifold preintegration \cite{forster2017manifold} accumulates the relative increments $(\Delta R_{t-1,t},\Delta\vect v_{t-1,t},\Delta\vect p_{t-1,t})$ on $\mathrm{SO}(3)\times\R^3\times\R^3$ over $k=2,\ldots,K$:
\begin{equation}
\begin{aligned}
 \Delta R_{t-1,k-\frac12}&=\Delta R_{t-1,k-1}\Exp(\tfrac12\bar{\vect\omega}_k\Delta\tau_{t,k}),\\
 \Delta R_{t-1,k}&=\Delta R_{t-1,k-1}\Exp(\bar{\vect\omega}_k\Delta\tau_{t,k}),\\
 \Delta\vect v_{t-1,k}&=\Delta\vect v_{t-1,k-1}+\Delta R_{t-1,k-\frac12}\bar{\vect a}_k\Delta\tau_{t,k},\\
 \Delta\vect p_{t-1,t}&=\sum_{k=2}^{K}\!\Bigl(\Delta\vect v_{t-1,k-1}\Delta\tau_{t,k}\\
   &\qquad\qquad +\tfrac12\Delta R_{t-1,k-\frac12}\bar{\vect a}_k\Delta\tau_{t,k}^2\Bigr),
\end{aligned}
\label{eq:classical-preint}
\end{equation}
with endpoint increments $\Delta R_{t-1,t}=\Delta R_{t-1,K}$ and $\Delta\vect v_{t-1,t}=\Delta\vect v_{t-1,K}$. Whereas factor-graph estimators \cite{forster2017manifold,qin2018vinsmono} formulate preintegration residuals between world-frame poses and velocities, a causal recurrent VIO network predicts relative inter-frame motion directly in local body coordinates. Applying an exact coordinate transformation of the world-frame kinematic relation into the interval-start body frame $b_{t-1}$ eliminates global pose dependence and yields the local relative displacement $\vect p_{t-1,t}$ (in frame $b_{t-1}$), together with the endpoint-frame transport of body velocity $\vect v_t^b$ and local gravity $\vect g_t^b$ (in frame $b_t$):
\begin{equation}
\begin{aligned}
 \vect p_{t-1,t}&=\vect v_{t-1}^b\Delta T_t-\tfrac12\vect g_{t-1}^b\Delta T_t^2+\Delta\vect p_{t-1,t},\\
 \vect v_t^b&=\Delta R_{t-1,t}^\top\!\left(\vect v_{t-1}^b-\vect g_{t-1}^b\Delta T_t+\Delta\vect v_{t-1,t}\right),\\
 \vect g_t^b&=\Delta R_{t-1,t}^\top\vect g_{t-1}^b.
\end{aligned}
\label{eq:classical-kinematics}
\end{equation}

Equations~\eqref{eq:classical-preint}--\eqref{eq:classical-kinematics} expose three fundamental properties of visual--inertial dynamics that directly dictate the structure of PhysVIO:
\begin{enumerate}
\item \textbf{Explicit navigation state as a physical prerequisite.} Equation~\eqref{eq:classical-kinematics} shows that raw specific force $\vect a$ alone cannot determine metric displacement $\vect p_{t-1,t}$ without knowing the preceding body velocity $\vect v_{t-1}^b$, local gravity $\vect g_{t-1}^b$, and sensor biases $(\vect b_{g,t-1},\vect b_{a,t-1})$. Encoding history solely in an unstructured latent vector forces a neural network to approximate $\mathrm{SO}(3)$ vector transport and double integration implicitly. PhysVIO therefore pairs an auxiliary latent context $\vect h_t$ with an explicit 12-D navigation posterior
\begin{equation}
 \vect s_t=[\vect v_t^b;\,\vect g_t^b;\,\vect b_{g,t};\,\vect b_{a,t}]\in\R^{12},
\label{eq:explicit-state}
\end{equation}
and conditions learned inertial motion inference directly on $\vect s_{t-1}$ (Section~\ref{sec:inertial-branch}).

\item \textbf{Observability asymmetry between $\mathrm{SO}(3)$ rotation and $\R^3$ translation.} In Eq.~\eqref{eq:classical-preint}, short-horizon rotation $\Delta R_{t-1,t}$ arises from single integration of high-rate gyroscope readings and enjoys high short-term precision, whereas $\Delta\vect p_{t-1,t}$ double-integrates noisy specific force and rapidly amplifies velocity and gravity errors. Conversely, a monocular image pair $(I_{t-1},I_t)$ provides rich relative translation and scene-level gravity cues in textured environments, yet degrades under blur or darkness and is scale-ambiguous in isolation. Exploiting this complementarity, PhysVIO anchors interval orientation to raw-gyroscope midpoint preintegration $R_t^{\rm imu}$, combines a gravity-compensated physics-integration path (Path~A, assisted by visual gravity residuals) with posterior-conditioned inertial regression (Path~B), and fuses visual and inertial translations via learned log-variance precision weights—enabling metric scale to be learned end to end through fused pose supervision (Sections~\ref{sec:visual-encoder}--\ref{sec:fusion-refinement}).

\item \textbf{Closed-loop predict--update recurrence with bounded refinement.} Open-loop integration of Eq.~\eqref{eq:classical-kinematics} drifts quadratically in position whenever velocity, gravity, or bias errors persist; conversely, unconstrained neural heads can override accurate gyroscope increments or allow internal navigation states to diverge while compensating at the output. Mirroring the predict--update structure of a geometric filter inside the network, PhysVIO propagates $\vect s_{t-1}$ analytically via exact midpoint kinematics to form a prior $\vect s_t^-$ and pose proposal $\vect\xi_t^p$, corrects velocity and gravity through bounded closed-loop innovation gates alongside exponentially retained bias updates, and applies tightly bounded final pose refinement conditioned on $\vect s_t$ and the propagation discrepancy $\vect\xi_t^p-\vect\xi_t^r$ (Section~\ref{sec:navigation-update}).
\end{enumerate}

\noindent\textit{Unified notation, rotation roles, and first-frame execution:} Throughout this section, matrices are written in italic uppercase ($R\in\mathrm{SO}(3)$, $T\in\mathrm{SE}(3)$) and vectors in bold lowercase. A local rigid motion from $b_{t-1}$ to $b_t$ is parameterized by $\vect\xi=[\vect t;\,\vect\phi]\in\R^6$, where $\vect t\in\R^3$ is metric translation in $b_{t-1}$ (metres) and $\vect\phi\in\R^3$ is the $\mathrm{SO}(3)$ rotation vector (radians) with $R=\Exp(\vect\phi)$ mapping vectors from $b_t$ to $b_{t-1}$. Superscripts identify stages consistently: ${\rm vis}$ and ${\rm imu}$ denote visual and inertial branches; ${\rm phys}$ and ${\rm learn}$ denote inertial Paths~A and~B; $f$, $r$, and $p$ denote fused, temporally refined, and physically propagated estimates; and $\hat{(\cdot)}$ denotes the final output. Three rotations play distinct roles across each interval: $R_t^{\rm imu}$ (Eq.~\eqref{eq:gyro-anchor}) is the raw-gyroscope midpoint prior anchoring local output orientation; $R_t^p$ (Eq.~\eqref{eq:physical-propagation}) is the bias-compensated midpoint rotation transporting the navigation state and velocity/gravity innovations into $b_t$; and $\hat R_t$ (Eq.~\eqref{eq:nav-correction}) is the final refined rotation used for $\mathrm{SE}(3)$ trajectory accumulation and next-window Path~A feedback. For numerical conditioning, network layers exchange coordinates standardized by training-set statistics, whereas all equations below are written in physical units (details in Section~\ref{sec:impl-details}). Together with $\vect s_t$ and $\vect h_t$, a decoupled feedback pair $(\vect u_t,\vect q_t)$ supplies post-refinement velocity and rotated gravity to the next Path~A window (Section~\ref{sec:feedback}), defining the streaming transition for $t\ge 2$:
\begin{equation}
\begin{aligned}
 (\hat{\vect\xi}_t,\vect s_t,\vect h_t,\vect u_t,\vect q_t)
 =\mathcal F_\theta(&I_{t-1},I_t,U_t;\\
 &\vect s_{t-1},\vect h_{t-1},\vect u_{t-1},\vect q_{t-1}).
\end{aligned}
\label{eq:full-recurrence}
\end{equation}
At sequence startup ($t=1$), where no prior recurrent states exist, execution proceeds strictly sequentially without circularity: (i) the visual branch computes $(\vect t_1^{\rm vis},R_1^{\rm vis},\vect f_1^{\rm vis},\vect\ell_1^{\rm vis})$; (ii) Path~A runs with $\vect u_0=\vect 0$ and no $\vect q_0$ to produce $(R_1^{\rm imu},\vect g_1^{\rm est},\vect\xi_1^{\rm phys})$; (iii) Path~B conditions $H_i$ on a startup context $\vect s_0^{\rm init}=[\vect t_1^{\rm vis}/\Delta T_1;\,\mathcal P_g(\bar{\vect a}_1);\,\vect 0;\,\vect 0]$ (where $\bar{\vect a}_1$ is the window-mean specific force) to output $(\vect\xi_1^{\rm imu},\vect\ell_1^{\rm imu})$; (iv) fusion and temporal refinement run with $\vect h_0=\vect 0$ to yield $(\vect t_1^r,R_1^r,\vect h_1)$; and (v) the navigation module constructs a starting-frame seed $\vect s_0^{\rm nav}=[\vect t_1^r/\Delta T_1;\,\mathcal P_g(\bar{\vect a}_1+\beta_g\tanh(\vect g_1^{\rm est}-\bar{\vect a}_1));\,\vect 0;\,\vect 0]$ in frame $b_0$ (note $\vect t_1^r/\Delta T_1$ already lies in $b_0$ and therefore requires no rotation) and executes Eqs.~\eqref{eq:physical-propagation}--\eqref{eq:velocity-feedback} directly on $\vect s_0^{\rm nav}$ to produce $\vect s_1$, $\hat{\vect\xi}_1$, and $(\vect u_1,\vect q_1)$.

\subsection{Geometrically Consistent Visual Branch and Uncertainty Head}
\label{sec:visual-encoder}
Following Design Principle~2, each streaming step begins by extracting complementary visual translation cues, scene-level spatial context, and visual reliability scores from $(I_{t-1},I_t)$ (Fig.~\ref{fig:framework}, Column~1). To balance cross-domain generalization with compact onboard computation, we employ a lightweight pretrained CNN--Transformer spatial encoder $\operatorname{Encoder}(\cdot)$ inspired by Lite-Mono~\cite{zhang2023litemono}—combining consecutive dilated convolutions for multi-scale local receptive fields with local--global attention blocks—followed by a shared visual pose head $h$ and a parallel visual scoring head (architectural dimensions in Section~\ref{sec:impl-details}).

A key geometric requirement of two-view visual odometry is exact motion invertibility: reversing the input image order must invert the predicted rigid transform, and identical frames must yield identity motion. Rather than hoping a network learns this symmetry approximately from data, we enforce it structurally by passing both forward $(I_{t-1},I_t)$ and reversed $(I_t,I_{t-1})$ pairs through the shared $\operatorname{Encoder}$ and pose head $h$ to construct an antisymmetric $\mathfrak{se}(3)$ twist:
\begin{equation}
\begin{aligned}
 \vect f_{t}^{\rm vis}&=\operatorname{Encoder}([I_{t-1},I_t]),\\
 \vect f_{t}^{\rm rev}&=\operatorname{Encoder}([I_t,I_{t-1}]),\\
 \vect\zeta_t&=\tfrac12\bigl(h(\vect f_{t}^{\rm vis})-h(\vect f_{t}^{\rm rev})\bigr)
                 \odot\vect d_\zeta=[\vect\rho_t;\,\vect\phi_t^{\rm vis}],
\end{aligned}
\label{eq:visual-twist}
\end{equation}
where $\vect d_\zeta$ is a fixed unit-balancing scale vector that harmonizes metre-scale translational components with radian-scale rotational components (Section~\ref{sec:impl-details}). Mapping $\vect\zeta_t$ onto $\mathrm{SE}(3)$ via the exponential map produces the visual relative motion
\begin{equation}
\begin{aligned}
 R_t^{\rm vis}&=\Exp(\vect\phi_t^{\rm vis}),\qquad
 \vect t_t^{\rm vis}=J(\vect\phi_t^{\rm vis})\vect\rho_t,\\
 T_t^{\rm vis}&=
 \begin{bmatrix}R_t^{\rm vis}&\vect t_t^{\rm vis}\\\vect0^\top&1\end{bmatrix},
\end{aligned}
\label{eq:visual-se3}
\end{equation}
where $J(\vect\phi)$ is the $\mathrm{SO}(3)$ left Jacobian \cite{barfoot2014uncertainty}. Using the $\mathrm{SE}(3)$ exponential map rather than regressing translation directly in $\R^3$ is geometrically essential: because reversing the image order negates the twist ($\vect\zeta_t^{\rm rev}=-\vect\zeta_t$), Eq.~\eqref{eq:visual-se3} guarantees exact Lie-group invertibility $T_t^{\rm rev}=(T_t^{\rm vis})^{-1}$—including the exact rotation-coupled translation inversion $\vect t_t^{\rm rev}=-(R_t^{\rm vis})^\top\vect t_t^{\rm vis}$—without duplicating parameters, whereas naive $\R^3$ subtraction violates rigid-body inversion whenever rotation is nonzero.

Beyond its relative pose $(\vect t_t^{\rm vis}, R_t^{\rm vis})$, the forward spatial feature $\vect f_t^{\rm vis}$ serves two downstream roles that tightly couple vision with inertial dynamics: (i) it feeds a bounded visual gravity-residual head in the inertial branch (Section~\ref{sec:inertial-branch}), allowing scene-level structural priors such as vertical edges, horizon lines, and ground-plane perspective to help separate gravity from linear acceleration; and (ii) it drives a parallel scoring head predicting six learned log-variance fusion scores $\vect\ell_t^{\rm vis}\in\R^6$ (of which only the first three translational entries $\vect\ell_{t,1:3}^{\rm vis}$ are read in Eq.~\eqref{eq:heterogeneous-fusion}, while the remaining three rotational entries are unused because orientation is gyro-anchored), enabling adaptive fusion (Section~\ref{sec:fusion-refinement}) to down-weight visual cues under motion blur, darkness, or dynamic clutter. Although monocular imagery alone is scale-ambiguous, end-to-end metric pose supervision backpropagates through visual--inertial fusion alongside scale-observing inertial dynamics, training the visual branch to output metric-consistent translations.

\subsection{Dual-Path State-Conditioned Inertial Processing}
\label{sec:inertial-branch}
While the visual branch provides texture-rich translation and structural cues, it degrades under rapid maneuvers or poor illumination. Conventional learning-based VIO encoders map raw IMU sequences directly into high-dimensional latent vectors and regress relative motion in a black-box manner, discarding the known analytical structure of inertial kinematics. Because IMU measurements obey explicit physical integration laws (Eqs.~\eqref{eq:classical-preint}--\eqref{eq:classical-kinematics}), PhysVIO instead structures inertial processing into two coordinated paths (Fig.~\ref{fig:framework}, Column~2): Path~A first computes a physically grounded coarse inertial motion estimate $\vect\xi_t^{\rm phys}$ via gyro-anchored preintegration and gravity-compensated velocity integration, and Path~B uses this coarse physical estimate to guide posterior-conditioned feature regression and inertial fusion.

\paragraph{Path~A: Gyro-anchored rotation and gravity-compensated velocity integration}
Motivated by the high short-term accuracy of single-integrated angular rate in Eq.~\eqref{eq:classical-preint}, Path~A anchors interval orientation directly to midpoint $\mathrm{SO}(3)$ preintegration of raw gyroscope readings:
\begin{equation}
 R_t^{\rm imu}=\prod_{k=2}^{K}\Exp\!\bigl(\tfrac12(\vect\omega_{t,k-1}+\vect\omega_{t,k})\Delta\tau_{t,k}\bigr).
\label{eq:gyro-anchor}
\end{equation}
The core principle behind using raw gyroscope readings here is \emph{timescale separation}: high-SNR, high-bandwidth raw gyroscope integration provides an accurate short-term attitude anchor for local motion estimation and downstream pose refinement, whereas slowly varying gyroscope bias $\vect b_g$ is tracked and compensated exclusively inside the long-horizon navigation posterior $\vect s_t$ (Section~\ref{sec:navigation-update}), preventing competing bias corrections across parallel branches.

To curb the quadratic error amplification of double-integrating raw specific force $\vect a=\vect a_{\rm lin}+\vect g$, Path~A removes gravity prior to velocity integration. Because braking, acceleration, or cornering confounds linear acceleration with gravity in $\vect a$, the Gravity Estimation Head combines a temporal accelerometer gravity predictor $G_a(\vect a_{t,1:K})$ with a bounded visual gravity residual $\beta_g\tanh(G_v(\vect f_t^{\rm vis}))$ driven by $\vect f_t^{\rm vis}$, then blends the result with the rotated gravity feedback $\vect q_{t-1}$ (expressed in $b_{t-1}$ via Eq.~\eqref{eq:velocity-feedback}; omitted at $t=1$). Over a short camera interval ($\Delta T_t\approx 0.1$\,s), Path~A approximates the local gravity vector as quasi-constant within the window and subtracts $\vect g_t^{\rm est}$ directly from each sample:
\begin{equation}
\begin{aligned}
 \vect g_t^{\ell}&=\mathcal P_g\!\bigl(G_a(\vect a_{t,1:K})+\beta_g\tanh(G_v(\vect f_t^{\rm vis}))\bigr),\\
 \vect g_t^{\rm est}&=\mathcal P_g(\vect g_t^{\ell}+\alpha_g\vect q_{t-1}),\\
 \vect a_{t,k}^{\rm clean}&=\vect a_{t,k}-\vect g_t^{\rm est},
\end{aligned}
\label{eq:learned-gravity}
\end{equation}
where $\mathcal P_g(\vect x)=g_0\,\vect x/\|\vect x\|$ projects onto the physical gravity sphere of magnitude $g_0$ (with numerical floor in Section~\ref{sec:impl-details}), $\beta_g$ limits the visual residual so degraded imagery cannot destabilize gravity alignment, and $\alpha_g\in[0,1]$ is a trainable feedback gain.

Rather than numerically integrating noisy $\vect a_{t,k}^{\rm clean}$ directly, a lightweight temporal velocity-increment predictor $V_\theta$ processes the joint sequence $[\vect a_{t,1:K}^{\rm clean};\,\vect\omega_{t,1:K}]$—implicitly accounting for intra-window body rotation and vibration—and outputs per-sample velocity increments $\delta\vect v_{t,k}^{\ell}$ directly in the common interval-start frame $b_{t-1}$. Accumulating these increments from the pose-derived velocity feedback $\vect u_{t-1}$ (also in $b_{t-1}$; zero at $t=1$) and applying trapezoidal integration yields a coordinate-consistent physics-guided motion proposal $\vect\xi_t^{\rm phys}$ in $b_{t-1}$:
\begin{equation}
\begin{aligned}
 \delta\vect v_{t,k}^{\ell}&=V_\theta([\vect a_{t,1:K}^{\rm clean};\,\vect\omega_{t,1:K}])_k,\\
 \vect v_{t,k}^{\ell}&=\vect u_{t-1}+\sum_{j=1}^{k}\delta\vect v_{t,j}^{\ell},\\
 \vect t_t^{\rm phys}&=\sum_{k=2}^{K}\tfrac12(\vect v_{t,k-1}^{\ell}+\vect v_{t,k}^{\ell})\Delta\tau_{t,k},\\
 \vect\xi_t^{\rm phys}&=[\vect t_t^{\rm phys};\,\Log(R_t^{\rm imu})].
\end{aligned}
\label{eq:learned-integration}
\end{equation}
Here $\delta\vect v_{t,1}^{\ell}$ serves as a learned correction to the initial velocity $\vect u_{t-1}$ at sample $k=1$ (and supplies the initial velocity at $t=1$ when $\vect u_0=\vect 0$), while $\delta\vect v_{t,k}^{\ell}$ ($k\ge 2$) accumulate velocity increments across the window before trapezoidal integration. Crucially, gravity removal in Eq.~\eqref{eq:learned-gravity} uses $\vect g_t^{\rm est}$ rather than the navigation-state gravity $\vect g_{t-1}^b$, keeping Path~A's gravity estimation separate from navigation-state storage.

\paragraph{Path~B: Physics-guided posterior-conditioned inertial regression}
Conventional inertial encoders compress the raw six-channel window $U_t$ into a high-dimensional temporal feature $\vect f_t^{\rm imu}$ (via a bidirectional recurrent encoder; Section~\ref{sec:impl-details}) and regress relative poses directly from $\vect f_t^{\rm imu}$. However, regressing metric displacement from $\vect f_t^{\rm imu}$ alone is physically underdetermined without knowing the preceding velocity, gravity, and sensor biases (Eq.~\eqref{eq:classical-kinematics}), and purely black-box regression lacks explicit kinematic grounding. Path~B addresses both limitations in two steps. First, conditioning the learned inertial head $H_i$ on the inherited 12-D navigation posterior $\vect s_{t-1}$ for $t\ge 2$ (and on the visual-derived startup context $\vect s_0^{\rm init}$ from Section~\ref{sec:method-overview} at $t=1$) resolves physical underdetermination and produces a state-conditioned motion estimate $\vect\xi_t^{\rm learn}$ that captures bias-aware and nonlinear motion patterns. Second, rather than relying solely on unconstrained feature regression, the inertial fusion head $F_i$ uses the physics-integrated coarse estimate $\vect\xi_t^{\rm phys}$ from Path~A to guide the fusion of $\vect\xi_t^{\rm learn}$ and the high-dimensional inertial representation $\vect f_t^{\rm imu}$:
\begin{equation}
\begin{aligned}
 \vect\xi_t^{\rm learn}&=H_i([\vect f_t^{\rm imu};\,\vect s_{t-1}]),\\
 \vect\xi_t^{\rm imu}&=F_i([\vect\xi_t^{\rm phys};\,\vect\xi_t^{\rm learn};\,\vect f_t^{\rm imu}])=[\vect t_t^{\rm imu};\,\vect\phi_t^{\rm imu}].
\end{aligned}
\label{eq:imu-heads}
\end{equation}
Because interval orientation is always anchored to raw-gyroscope preintegration $R_t^{\rm imu}$ (Eq.~\eqref{eq:gyro-anchor}), only the translational sub-vector $\vect t_t^{\rm imu}$ from $F_i$ enters downstream fusion (Eq.~\eqref{eq:heterogeneous-fusion}), while $\vect\phi_t^{\rm imu}$ is not used for rotation fusion. In addition, the discrepancy between the physics-integrated coarse estimate $\vect\xi_t^{\rm phys}$ and the posterior-conditioned learned estimate $\vect\xi_t^{\rm learn}$—evaluated together with $\vect f_t^{\rm imu}$—directly reflects inertial reliability under vibration, abrupt maneuvers, or transient bias excursions. A parallel inertial scoring head therefore maps $[\vect f_t^{\rm imu};\,\vect\xi_t^{\rm phys};\,\vect\xi_t^{\rm learn}]$ to six learned log-variance fusion scores $\vect\ell_t^{\rm imu}\in\R^6$, whose first three translational components enter Eq.~\eqref{eq:heterogeneous-fusion} (while the last three rotational entries are unused).

\subsection{Precision-Weighted Translation Fusion and Bounded Temporal Refinement}
\label{sec:fusion-refinement}
Having obtained complementary motion estimates and learned log-variance fusion scores from the visual branch ($(\vect t_t^{\rm vis},\vect\ell_t^{\rm vis})$) and the dual-path inertial branch ($(\vect t_t^{\rm imu},R_t^{\rm imu},\vect\ell_t^{\rm imu})$), Column~3 of Fig.~\ref{fig:framework} resolves two distinct challenges: (i) combining heterogeneous modalities without allowing a degraded sensor to corrupt the fused pose, and (ii) exploiting multi-frame temporal continuity without permitting unconstrained neural layers to inject cumulative heading drift.

\paragraph{Inverse-variance precision-weighted translation fusion}
Conventional learned VIO typically concatenates visual and inertial feature maps and regresses 6-DoF motion jointly through a black-box MLP. As noted in Section~I, such feature-level fusion often leads to visual dominance and weak inertial participation during training, allows corrupted visual features (darkness, blur, or dynamic clutter) to leak through shared weights, and degrades short-term rotational precision by blending noisy visual orientation with gyroscope increments. Guided by Design Principle~2, PhysVIO decouples rotation from translation at fusion: interval orientation $R_t^f$ is always anchored directly to the raw-gyroscope preintegration prior $R_t^{\rm imu}$ from Eq.~\eqref{eq:gyro-anchor}, while the visual and inertial translations $(\vect t_t^{\rm vis},\vect t_t^{\rm imu})$ are combined via a numerically stabilized inverse-variance weighting scheme motivated by heteroscedastic Gaussian fusion:
\begin{equation}
\begin{aligned}
 \vect w_t^{\rm vis}&=\exp\!\bigl(-\operatorname{clip}(\vect\ell_{t,1:3}^{\rm vis},-\ell_{\max},\ell_{\max})\bigr),\\
 \vect w_t^{\rm imu}&=\exp\!\bigl(-\operatorname{clip}(\vect\ell_{t,1:3}^{\rm imu},-\ell_{\max},\ell_{\max})\bigr),\\
 \vect t_t^f&=
 \frac{\vect w_t^{\rm vis}\odot\vect t_t^{\rm vis}+
       \vect w_t^{\rm imu}\odot\vect t_t^{\rm imu}}
      {\vect w_t^{\rm vis}+\vect w_t^{\rm imu}+\epsilon},
 \qquad R_t^f=R_t^{\rm imu},
\end{aligned}
\label{eq:heterogeneous-fusion}
\end{equation}
where $\ell_{\max}$ bounds the dynamic range of precision weights to prevent numerical overflow or hard single-modality collapse, and $\epsilon$ ensures denominator stability (values in Section~\ref{sec:impl-details}). Note that $\vect\ell_{t,1:3}^{\rm vis}$ and $\vect\ell_{t,1:3}^{\rm imu}$ are trained end to end through the fused pose loss (Section~\ref{sec:optimization}) as adaptive inverse-variance fusion scores rather than via an explicit probabilistic likelihood-calibration term. Requiring zero extra fusion parameters, Eq.~\eqref{eq:heterogeneous-fusion} automatically down-weights corrupted visual translations during darkness or dynamic occlusion while leveraging sharp visual parallax in textured scenes.

\paragraph{Residual temporal refinement with rate-bounded $\mathrm{SO}(3)$ perturbation}
Because Eq.~\eqref{eq:heterogeneous-fusion} operates on a single interval, it cannot smooth transient frame-to-frame jitter or capture multi-frame motion continuity. We therefore project and concatenate $(\vect f_t^{\rm vis},\vect f_t^{\rm imu})$ into a joint context vector $\vect c_t$, advance the auxiliary latent temporal state $\vect h_t$ via a GRU cell, and predict pose residuals $[\delta\vect t_t^r;\,\vect r_t^{\rm rot}]$ around the fused estimate through a zero-initialized refinement head $H_r$ (so optimization starts directly from the exact fused and gyro-anchored pose):
\begin{equation}
\begin{aligned}
 \vect h_t&=\operatorname{GRUCell}\!\bigl([\vect\xi_t^f;\,\vect c_t],\,\vect h_{t-1}\bigr),\\
 [\delta\vect t_t^r;\,\vect r_t^{\rm rot}]&=H_r([\vect h_t;\,\vect\xi_t^f]).
\end{aligned}
\label{eq:temporal-gru}
\end{equation}
Crucially, translation and rotation residuals are applied asymmetrically to reflect their distinct drift mechanics. While translational jitter can be smoothed directly in $\R^3$ ($\vect t_t^r=\vect t_t^f+\delta\vect t_t^r$), even small unconstrained rotational biases from a recurrent network compound quadratically into severe long-horizon trajectory drift. We therefore constrain the rotational residual through a smooth isotropic radial envelope parameterized by a maximum angular-rate bound $\Omega_{\max}$ and right-compose the resulting small perturbation on $\mathrm{SO}(3)$:
\begin{equation}
\begin{aligned}
 \vect t_t^r&=\vect t_t^f+\delta\vect t_t^r,\\
 \delta\vect\theta_t^r&=\Omega_{\max}\Delta T_t\,
       \frac{\vect r_t^{\rm rot}}{\sqrt{1+\|\vect r_t^{\rm rot}\|_2^2}},\\
 R_t^r&=R_t^{\rm imu}\Exp(\delta\vect\theta_t^r).
\end{aligned}
\label{eq:temporal-refinement}
\end{equation}
This construction enforces three geometric and physical safeguards: (i) radial normalization $\vect r_t^{\rm rot}/\sqrt{1+\|\vect r_t^{\rm rot}\|_2^2}$ caps $\|\delta\vect\theta_t^r\|_2<\Omega_{\max}\Delta T_t$ while preserving the exact rotation axis without elementwise distortion; (ii) scaling proportionally to $\Delta T_t$ keeps the angular-rate ceiling physically invariant across camera frame rates; and (iii) right-composition on $\mathrm{SO}(3)$ confines temporal refinement to a small local correction around $R_t^{\rm imu}$, suppressing local gyro noise without ever overriding the gyroscope prior. Both the refined pose $\vect\xi_t^r=[\vect t_t^r;\,\Log(R_t^r)]$ and the updated latent context $\vect h_t$ then feed into the closed-loop navigation module.

\subsection{Closed-Loop Midpoint Propagation, Innovation Gating, and Pose Correction}
\label{sec:navigation-update}
While $(\vect\xi_t^r,\vect h_t)$ capture multi-frame visual--inertial cues, maintaining long-horizon metric consistency requires explicitly propagating and correcting the physical navigation state (Design Principle~3; Fig.~\ref{fig:framework}, Column~4). For every interval $t\ge 1$—using the startup seed $\vect s_0^{\rm nav}$ at $t=1$ (Section~\ref{sec:method-overview}) and the preceding posterior $\vect s_{t-1}$ for $t\ge 2$—the module executes a differentiable predict--update--correct cycle.

\paragraph{Prediction via midpoint discrete-time propagation}
Unpacking the input navigation state $\vect s_{t-1}=[\vect v_{t-1}^b;\,\vect g_{t-1}^b;\,\vect b_{g,t-1};\,\vect b_{a,t-1}]$ (or $\vect s_0^{\rm nav}$ at $t=1$), the prediction step directly executes the midpoint discrete-time preintegration and local-frame kinematic transformation of Eqs.~\eqref{eq:classical-preint}--\eqref{eq:classical-kinematics} over $U_t$ (denoted $\operatorname{MidpointProp}(\vect s_{t-1},U_t)$ in Fig.~\ref{fig:framework}), yielding both the analytical pose proposal $\vect\xi_t^p$ and the endpoint-frame state prior $\vect s_t^-$:
\begin{equation}
\begin{aligned}
 (\vect s_t^-,\,\vect\xi_t^p)&=\operatorname{MidpointProp}(\vect s_{t-1},U_t),\\
 R_t^p&=\Delta R_{t-1,t},\quad \vect t_t^p=\vect p_{t-1,t},\quad \vect\xi_t^p=[\vect t_t^p;\,\Log(R_t^p)],\\
 \vect s_t^-&=[\vect v_t^-;\,\vect g_t^-;\,\vect b_{g,t-1};\,\vect b_{a,t-1}],
\end{aligned}
\label{eq:physical-propagation}
\end{equation}
where $\vect v_t^-$ equals the transported velocity $\vect v_t^b$ from Eq.~\eqref{eq:classical-kinematics} and $\vect g_t^-=\mathcal P_g((R_t^p)^\top\vect g_{t-1}^b)$ re-projects the rotated gravity onto the $g_0$ sphere for numerical precision.

\paragraph{Update via closed-loop innovation gates and bounded residuals}
Left open-loop, Eq.~\eqref{eq:physical-propagation} would integrate residual velocity and gravity errors into quadratic position drift. We therefore close the loop using visual--inertial innovations derived from $\vect t_t^r$ and $\vect g_t^{\rm est}$. Specifically, rotating the refined average displacement velocity into the endpoint frame provides the velocity observation $\vect v_t^{\rm obs}=(R_t^p)^\top\vect t_t^r/\Delta T_t$, while projecting the rotated gravity estimate $\mathcal P_g((R_t^p)^\top\vect g_t^{\rm est})$ onto the tangent plane $T_{\vect g_t^-}$ of the gravity sphere at $\vect g_t^-$ yields a geometrically valid gravity innovation:
\begin{equation}
\begin{aligned}
 \vect\eta_{v,t}&=\vect v_t^{\rm obs}-\vect v_t^-,\\
 \vect K_{v,t}&=k_{v,\max}\,\sigma\!\left(\operatorname{MLP}_v([\vect h_t;\,\tilde{\vect v}_t^-;\,\tilde{\vect\eta}_{v,t}])\right)\in(0,k_{v,\max})^3,\\
 \vect\eta_{g,t}&=\operatorname{Proj}_{T_{\vect g_t^-}}\!\Bigl(\mathcal P_g\bigl((R_t^p)^\top\vect g_t^{\rm est}\bigr)-\vect g_t^-\Bigr),\\
 k_{g,t}&=k_{g,\max}\,\sigma\!\left(\operatorname{MLP}_g([\vect h_t;\,\tilde{\vect g}_t^-;\,\tilde{\vect\eta}_{g,t}])\right)\in(0,k_{g,\max}),
\end{aligned}
\label{eq:innovation-gates}
\end{equation}
where $\tilde{(\cdot)}$ denotes fixed physical-scale normalization of gate inputs and $\operatorname{Proj}_{T_{\vect g}}(\vect y)=\vect y-\frac{\vect y^\top\vect g}{\|\vect g\|^2}\vect g$ removes radial components orthogonal to the gravity sphere.

Two physical considerations motivate bounding the gates by $(k_{v,\max},k_{g,\max})$ rather than overwriting the prior. First, $\vect v_t^{\rm obs}$ is an interval-average velocity rotated into $b_t$ rather than the instantaneous endpoint velocity, introducing an $O(\tfrac12\vect a_{\rm lin}\Delta T_t)$ discretization gap during abrupt acceleration or braking; adaptive gating $\vect K_{v,t}$ attenuates this gap instead of injecting maneuver bias into $\vect v_t^b$. Second, projecting $\vect\eta_{g,t}$ onto $T_{\vect g_t^-}$ keeps the gated gravity innovation $k_{g,t}\vect\eta_{g,t}$ tangent to the gravity sphere, while $\mathcal P_g(\cdot)$ in Eq.~\eqref{eq:state-update} subsequently restores the exact magnitude $g_0$ after adding the bounded learned residual $\delta\vect g_t$. In parallel, a state residual head $H_s$ predicts bounded per-component increments $\delta\vect s_t=[\delta\vect v_t;\,\delta\vect g_t;\,\delta\vect b_{g,t};\,\delta\vect b_{a,t}]=\vect l_s\odot\tanh(H_s([\vect h_t;\,\tilde{\vect s}_t^-]))$. Combining gated innovations, bounded residuals, exponential bias retention $\lambda_t=\exp(-\Delta T_t/\tau_b)$, and smooth physical caps $(v_{\max},b_{g,\max},b_{a,\max})$ yields the updated posterior $\vect s_t$:
\begin{equation}
\begin{aligned}
 \vect v_t^b&=\operatorname{clip}(\vect v_t^-+\vect K_{v,t}\odot\vect\eta_{v,t}+\delta\vect v_t,\,-v_{\max},\,v_{\max}),\\
 \vect g_t^b&=\mathcal P_g(\vect g_t^-+k_{g,t}\vect\eta_{g,t}+\delta\vect g_t),\\
 \vect b_{g,t}&=b_{g,\max}\tanh\!\bigl((\lambda_t\vect b_{g,t-1}+\delta\vect b_{g,t})/b_{g,\max}\bigr),\\
 \vect b_{a,t}&=b_{a,\max}\tanh\!\bigl((\lambda_t\vect b_{a,t-1}+\delta\vect b_{a,t})/b_{a,\max}\bigr).
\end{aligned}
\label{eq:state-update}
\end{equation}
Exponential retention $\lambda_t$ acts as a physically grounded first-order Gauss--Markov prior on sensor biases, preventing long-horizon random-walk saturation while allowing gradual tracking of true bias drift.

\paragraph{Propagation-coupled final pose correction}
Finally, to reconcile the neural temporal estimate $\vect\xi_t^r$ with the physically propagated kinematics $\vect\xi_t^p$, a navigation pose head $H_n$ conditions on $\vect h_t$, the updated posterior $\vect s_t$, and the propagation--refinement discrepancy $\vect\xi_t^p-\vect\xi_t^r$ to predict a tightly bounded 6-DoF correction:
\begin{equation}
\begin{aligned}
 [\delta\vect t_t^n;\,\delta\vect\theta_t^n]
 &=\vect l_n\odot\tanh\!\bigl(H_n([\vect h_t;\,\tilde{\vect s}_t;\,\widetilde{\vect\xi_t^p-\vect\xi_t^r}])\bigr),\\
 \vect l_n&=[l_t\vect 1_3;\,l_\theta\vect 1_3],\\
 \hat{\vect t}_t&=\vect t_t^r+\delta\vect t_t^n,\qquad
 \hat R_t=R_t^r\Exp(\delta\vect\theta_t^n),
\end{aligned}
\label{eq:nav-correction}
\end{equation}
where $l_t$ and $l_\theta$ enforce per-axis (elementwise) caps on translational and rotational corrections ($|\delta\theta_{t,j}^n|<l_\theta$ for each axis $j$, implying $\|\delta\vect\theta_t^n\|_2<\sqrt{3}\,l_\theta$; exact values in Section~\ref{sec:impl-details}). Substituting Eq.~\eqref{eq:temporal-refinement} into Eq.~\eqref{eq:nav-correction} gives the double-bounded anchored rotation $\hat R_t=R_t^{\rm imu}\Exp(\delta\vect\theta_t^r)\Exp(\delta\vect\theta_t^n)$, capping single-step neural deviation from the raw-gyroscope prior $R_t^{\rm imu}$ while permitting small, physically consistent refinements on $\mathrm{SO}(3)$.

\subsection{State Feedback and Online Inference}
\label{sec:feedback}
With the interval update complete, PhysVIO must prepare the recurrent inputs for interval $t+1$. Whereas Section~\ref{sec:navigation-update} used the intra-step observation $\vect v_t^{\rm obs}$ to close the innovation loop on the explicit navigation posterior $\vect s_t$, the final pose $(\hat{\vect t}_t,\hat R_t)$ separately produces a post-refinement feedback pair $(\vect u_t,\vect q_t)$ dedicated exclusively to initializing the next interval's Path~A integration (Eqs.~\eqref{eq:learned-gravity}--\eqref{eq:learned-integration}):
\begin{equation}
 \vect u_t=\alpha_v\frac{\hat R_t^\top\hat{\vect t}_t}{\Delta T_t},\qquad
 \vect q_t=\hat R_t^\top\vect g_t^{\rm est},
\label{eq:velocity-feedback}
\end{equation}
where $\alpha_v\in[0,1]$ is a trainable scalar gain (paired with $\alpha_g$ in Eq.~\eqref{eq:learned-gravity}). Maintaining $(\vect u_t,\vect q_t)$ as a separate feedback pair dedicated to initializing the next interval's Path~A avoids writing Path~A's internal velocity/gravity directly into the navigation posterior $\vect s_t$ (while Path~A still influences $\vect s_t$ indirectly through translation fusion and the closed-loop innovation update in Eq.~\eqref{eq:innovation-gates}), furnishing Path~A with an updated endpoint-frame velocity and gravity reference at $t+1$.

During online streaming inference, the recurrent tuple $(\vect h_t,\vect s_t,\vect u_t,\vect q_t)$ propagates forward with constant memory and is reset only at sequence boundaries. Global trajectories are accumulated causally in $\mathrm{SE}(3)$ from the fixed initial reference frame:
\begin{equation}
 T_t^{\rm global}=T_{t-1}^{\rm global}T_t^{\rm local},
 \qquad
 T_t^{\rm local}=
 \begin{bmatrix}\hat R_t&\hat{\vect t}_t\\\vect0^\top&1\end{bmatrix}.
\label{eq:se3-accumulation}
\end{equation}

\subsection{Loss Functions and Training}\label{sec:optimization}
To ensure that both global trajectories and internal physical variables remain faithful to true kinematics, all modules of PhysVIO are optimized jointly end to end over contiguous multi-interval windows (propagating recurrent states within each window and resetting them between windows). The total training objective decomposes into four physically meaningful groups:
\begin{equation}
 \mathcal L=\mathcal L_{\rm pose}+\mathcal L_{\rm nav}+\mathcal L_{\rm aux}+\mathcal L_{\rm cons}.
\label{eq:total-loss}
\end{equation}

\paragraph{Local and composed-window pose supervision ($\mathcal L_{\rm pose}$)}
Denoting the elementwise smooth-$L_1$ loss by $\ell_\beta$ and ground-truth quantities by $(\cdot)^*$, $\mathcal L_{\rm pose}$ jointly penalizes single-interval relative error $(\hat{\vect t}_t,\hat R_t)$ and composed multi-step window drift $(\hat{\vect p}_t,\hat R_t^{\rm win})$ accumulated from identity within each training window:
\begin{equation}
\begin{aligned}
 \mathcal L_{\rm local}&=\ell_{\beta_t}(\hat{\vect t}_t,\vect t_t^*)
 +\lambda_R\,\ell_{\beta_R}\!\bigl(\Log((R_t^*)^\top\hat R_t),\vect0\bigr),\\
 \mathcal L_{\rm pose}&=\mathcal L_{\rm local}
 +\lambda_p\,\ell_{\beta_p}(\hat{\vect p}_t,\vect p_t^*)\\
 &\quad+\lambda_{R,{\rm win}}\,\ell_{\beta_{R,{\rm win}}}\!\bigl(\Log((R_t^{{\rm win},*})^\top\hat R_t^{\rm win}),\vect0\bigr).
\end{aligned}
\label{eq:pose-loss}
\end{equation}
Including the composed-window term directly penalizes correlated heading and scale errors that single-step regression losses overlook.

\paragraph{Explicit navigation-state and propagation supervision ($\mathcal L_{\rm nav}$)}
To prevent the explicit state $\vect s_t$ from degenerating into an arbitrary latent vector, $\mathcal L_{\rm nav}$ anchors each physical quantity to its true kinematic meaning: smooth-$L_1$ supervision on endpoint body velocity $\vect v_t^b$, cosine-direction supervision ($1-\cos$) on navigation gravity $\vect g_t^b$ and rotated Path~A gravity $\vect g_t^{\rm est}$, local and multi-horizon composed $\mathrm{SO}(3)$ supervision on the midpoint-propagated proposal $(\vect t_t^p,R_t^p)$, eight-step state-change supervision to encourage smooth temporal evolution, and lightweight regularization on bias increments (requiring no bias ground truth).

\paragraph{Auxiliary visual supervision and consistency regularization ($\mathcal L_{\rm aux},\mathcal L_{\rm cons}$)}
$\mathcal L_{\rm aux}$ applies local metric pose supervision directly to the visual output $(\vect t_t^{\rm vis},R_t^{\rm vis})$ so the visual encoder maintains well-calibrated features even when inertial fusion dominates. Finally, $\mathcal L_{\rm cons}$ combines (i) two-view visual-pair consistency across composed two-interval, reversed, and identical-image pairs, and (ii) zero-mean window regularization on the navigation rotation residual $\|\frac{1}{L}\sum_{t=1}^L\delta\vect\theta_t^n\|_2^2$, which suppresses systematic heading bias in $\delta\vect\theta_t^n$ without restricting zero-mean local corrections. Complete loss weights, backbone initialization, IMU resampling, and optimizer schedules are documented in Section~\ref{sec:impl-details}.

\section{Experiments}
\subsection{Evaluation questions and protocol}\label{sec:experiments}
Our experiments directly test the four claims motivated in Section~I: (i) whether embedding explicit navigation-state recurrence improves long-horizon metric accuracy and low-light/cross-modality resilience over both classical model-based VIO and latent-memory learned VIO; (ii) whether explicit state recurrence outperforms parameter-matched latent memory (even with matched navigation-state and pose-proposal auxiliary supervision) and whether posterior conditioning (\textbf{H1}) and analytical physical propagation (\textbf{H2}) act synergistically; (iii) whether PhysVIO overcomes visual dominance by actively leveraging inertial dynamics—verified via adaptive modality weighting, internal physical-state fidelity audits, and controlled IMU-noise, blur, and blackout stress tests; and (iv) whether offloading inertial kinematics to explicit physical recurrence yields a compact, real-time estimator deployable on low-power edge hardware and real-world dynamic urban roads.

\rev{We evaluate PhysVIO across five datasets organized into four operating regimes that align directly with the subsequent experimental subsections: (1) \textit{outdoor ground-vehicle driving} on RGB KITTI \cite{geiger2012weber}, where drive 0033 serves as the held-out validation sequence (excluded from gradient updates and used for checkpoint selection) and drive 0034 serves as the held-out test sequence (excluded from both training and checkpoint selection); (2) \textit{indoor aerial flight} on EuRoC \cite{burri2016euroc}, where \texttt{MH\_02\_easy} and \texttt{MH\_01\_easy} are held out from training for testing; (3) \textit{day-to-night and cross-modality RGB/thermal sensing} on VIVID++ \cite{lee2022vivid} (trained on \texttt{campus\_day1}/\texttt{day2}, validated on held-out \texttt{campus\_evening}, and tested on held-out \texttt{campus\_night}) and M2DGR \cite{yin2022m2dgr} (evaluated on validation/diagnostic \texttt{street\_08} and held-out test \texttt{street\_10}); and (4) \textit{high-dynamic real-world urban streets} on our self-collected CS-VIO dataset (Section~\ref{sec:changsha}), whose evaluated road segment (CS-VIO-01) is strictly disjoint from local training sequences.} Across all benchmarks and tables (Tables~\ref{tab:rgb-benchmarks}--\ref{tab:network-efficiency}), the reference \textit{PhysVIO (Ours)} / \textit{full} row consistently reports the complete closed-loop anchored PhysVIO model. In Sections~\ref{sec:memory-ablation} and~\ref{sec:state-path-ablation}, all ablated variants (\textit{latent}, \textit{latent\_aux}, A0B0, A0B1, A1B0) are trained under matched parameter budgets, while Section~\ref{sec:physical-state-audit} further disentangles closed-loop innovation gating and raw-gyro rotation anchoring.

We compare PhysVIO against learned baselines (VINet \cite{clark2017vinet}, INF-VIO \cite{zhang2022infoodometry}, WormVIO \cite{zheng2026wormvio}, VIFT \cite{kurt2024vift}, DeepVIO \cite{han2019deepvio}, and self-supervised BotVIO \cite{weiBotvioRepository}) and classical estimators (VINS-Fusion \cite{qin2019vinsfusion} and ORB-SLAM3 \cite{campos2021orbslam3}) where applicable. Throughout the paper, absolute trajectory error (ATE) denotes unaligned three-dimensional position RMSE in a fixed reference frame initialized once at sequence start, with no post-hoc rotation, translation, or scale alignment; rotational RPE$_r$ is computed in degrees via $\arccos(\operatorname{clip}((\operatorname{tr}(\Delta R_{\mathrm{gt}}^\top\Delta R_{\mathrm{pred}})-1)/2,-1,1))$. \rev{Because the self-supervised BotVIO baseline is trained purely via monocular photometric reprojection self-supervision without ground-truth metric pose labels or an explicit metric IMU-scale constraint in its training objective, its predicted trajectories remain up-to-scale; we therefore apply a unified post-hoc 7-DoF $\mathrm{Sim}(3)$ (scale and rigid $\mathrm{SE}(3)$) alignment to BotVIO across all five benchmarks (marked with $^*$ in Tables~\ref{tab:rgb-benchmarks}--\ref{tab:multimodal-benchmarks} and~\ref{tab:changsha-road}),} whereas PhysVIO and all other supervised and classical methods are evaluated without post-hoc scale fitting. Tables report ATE (m) alongside adjacent-frame translational RPE$_t$ (m) and rotational RPE$_r$ ($^\circ$). Within each dataset, compared methods use the same project data split where training applies, input sampling rate, and frame-correspondence convention. The BotVIO alignment is an exception to the fixed-frame scoring protocol. Under this common protocol (which specifically evaluates zero-delay, loop-free causal streaming output from the initial frame without post-hoc alignment or offline bundle adjustment), classical monocular--inertial estimators—which are naturally constrained by scale observability and initialization delay under planar constant-velocity driving without stereo or loop closure—are recorded explicitly as failure or N/A entries whenever initialization fails or tracking is lost.

\subsection{Implementation and training details}\label{sec:impl-details}
The visual branch uses $192\times640$ inputs (default) and a Lite-Mono-inspired pretrained CNN--Transformer spatial backbone (1.19\,M parameters; frozen batch-normalization running statistics, trainable convolutional and affine weights) feeding a 512-D readout and shared MLP pose/score heads ($\vect d_\zeta=[1,1,1,0.1,0.1,0.1]$, dropout 0.2; 3.76\,M visual parameters total). The inertial branch encodes resampled 6-axis windows with a 2-layer BiGRU (256-D $\vect f_t^{\rm imu}$, dropout 0.1; 0.73\,M inertial parameters), followed by a 384-D temporal GRU and refinement head (1.14\,M), navigation/pose heads (0.18\,M), context projections (0.33\,M), and closed-loop innovation gates (0.05\,M), totaling 6,172,309 active parameters (24.69\,MB in FP32). Physical and numerical constants are fixed across all datasets: $g_0=9.81\,\mathrm{m/s^2}$ (projection floor $10^{-6}$, $\beta_g=0.25$), fusion score clip $\ell_{\max}=5$ ($\epsilon=10^{-6}$), temporal rotation cap $\Omega_{\max}=0.003\,\mathrm{rad/s}$ ($\Delta T_{\min}=10^{-4}\,\mathrm{s}$), bias retention $\tau_b=20\,\mathrm{s}$ with per-axis caps $b_{g,\max}=2.0\,\mathrm{mrad/s}$ and $b_{a,\max}=0.5\,\mathrm{m/s^2}$, and navigation pose correction caps $l_t=0.3\,\mathrm{m}$ and $l_\theta=0.0004\,\mathrm{rad}$ per axis. Network layers exchange pose coordinates standardized by training-split statistics. Training uses AdamW ($\beta_1=0.9$, $\beta_2=0.999$, seed 1337, ReduceLROnPlateau) in two stages: (1) shuffled local windows with zero-mean Gaussian IMU augmentation ($\sigma_a=0.005\,\mathrm{m/s^2}$, $\sigma_\omega=0.00025\,\mathrm{rad/s}$); and (2) contiguous sequence windows carrying detached recurrent states across boundaries with validation early stopping, supervising local/multi-step poses, navigation states (weights: velocity 0.1, gravity 0.03, bias increments 0.05, 8-step state change 0.05, pose proposal 0.01), multi-horizon propagated rotation (weight 2.0 when analytical midpoint propagation is active), visual auxiliary pose, and zero-mean rotation-residual regularization. Workstation timing runs on an RTX 3090 (PyTorch 2.3, CUDA 12.1) and edge timing on a 30\,W Jetson AGX Orin (PyTorch 2.1, CUDA 11.4), both in FP32 (TF32 disabled, batch size 1, 4 CPU threads, GPU-resident inputs). For the IMU noise stress test on KITTI 0033 (1,583 frames), zero-mean i.i.d.\ Gaussian noise (seed 1337) is added identically to both inertial inputs across the six levels in Table~\ref{tab:kitti-imu-noise}.

\subsection{Trajectory accuracy across datasets and modalities}
\begin{figure*}[!t]
\centering
\includegraphics[width=0.82\textwidth]{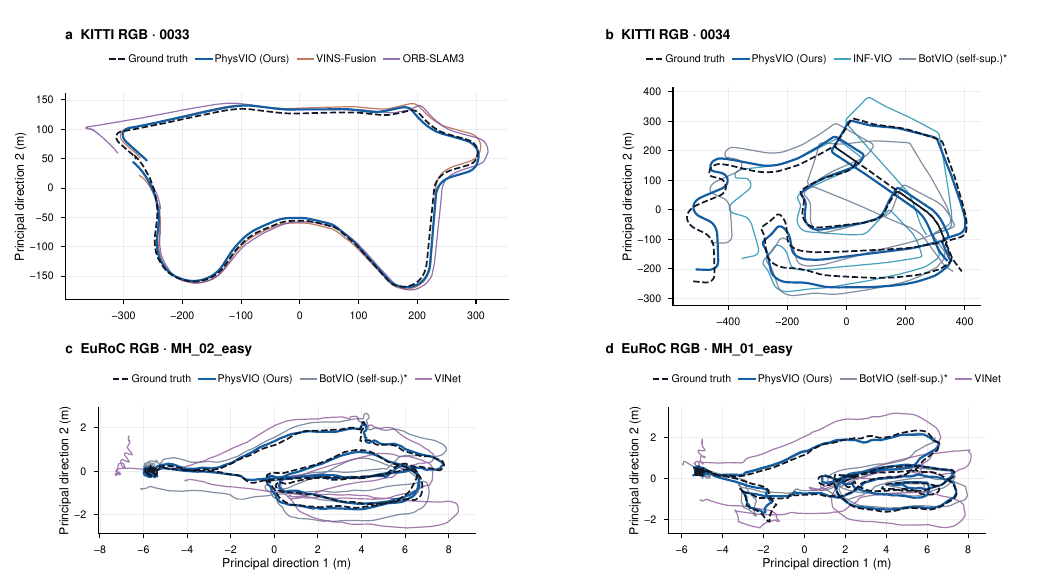}
\caption{RGB trajectory comparisons on held-out KITTI drives 0033/0034 (top) and EuRoC machine-hall sequences (bottom), projected onto the principal ground-truth plane and rigidly aligned for visualization only (table metrics are unaligned).}
\label{fig:rgb-geometry-trajectories}
\end{figure*}
Tables~\ref{tab:rgb-benchmarks}--\ref{tab:multimodal-benchmarks} and Fig.~\ref{fig:rgb-geometry-trajectories} evaluate PhysVIO against classical and learning-based baselines across three distinct operating regimes. Rather than merely lowering instantaneous regression error, the cross-regime results demonstrate three core capabilities:
\begin{enumerate}
\item \textit{Long-horizon heading and metric-scale stability in outdoor ground driving (Table~\ref{tab:rgb-benchmarks}(a), Fig.~\ref{fig:rgb-geometry-trajectories}).} Over multi-kilometer planar routes with extended straightaways and wide turns, latent-memory learned estimators accumulate correlated heading and scale drift, while loop-free causal classical VIO remains susceptible to severe yaw/scale divergence. PhysVIO achieves the lowest unaligned 3D ATE across both held-out driving sequences—reducing long-horizon drift by 39\%--59\% relative to the strongest causal classical VIO and by 46\%--75\% relative to the strongest learned baselines—confirming that explicit velocity/gravity recurrence and raw-gyroscope rotation anchoring effectively bound multi-kilometer drift.
\item \textit{Agile 6-DoF tracking in indoor aerial flight (Table~\ref{tab:rgb-benchmarks}(b), Fig.~\ref{fig:rgb-geometry-trajectories}).} Rapid three-axis rotations, vertical maneuvers, and tight indoor trajectories test whether explicit inertial coupling generalizes beyond planar vehicles. Under the shared zero-delay streaming protocol, PhysVIO attains the lowest trajectory error among all learned baselines and outperforms causal online classical VIO without offline bundle adjustment, demonstrating that explicit navigation-state recurrence transfers directly to agile 6-DoF aerial dynamics.
\item \textit{Cross-modality and illumination-degradation resilience (Table~\ref{tab:multimodal-benchmarks}).} Under severe day-to-night illumination shifts, low-contrast urban-night scenes, and low-gradient thermal imagery, feature-based monocular--inertial pipelines fail to initialize or lose tracking altogether. By contrast, PhysVIO sustains continuous tracking across both RGB and thermal inputs, roughly halving accumulated drift relative to competing learned baselines and leveraging thermal sensing to mitigate severe night-time RGB degradation.
\end{enumerate}
Across all three regimes, lower global ATE does not always coincide with lower single-step RPE: several baselines with small adjacent-frame error still diverge globally, confirming that long-horizon accuracy is governed primarily by temporal error correlation and physical state consistency. Tables~\ref{tab:rgb-benchmarks}--\ref{tab:multimodal-benchmarks} report per-benchmark metrics (retaining tracking failures explicitly and highlighting the best value per metric in bold).
\begin{table*}[t]
\centering
\footnotesize
\caption{RGB trajectory accuracy on outdoor ground-driving (KITTI) and indoor 6-DoF aerial (EuRoC MAV) benchmarks under causal online streaming.}
\label{tab:rgb-benchmarks}
\setlength{\tabcolsep}{3pt}
\renewcommand{\arraystretch}{0.95}
\begin{tabular*}{\textwidth}{@{\extracolsep{\fill}}lrrrrrr@{}}
\toprule
\multicolumn{7}{@{}l}{\textbf{(a) KITTI RGB (Outdoor Ground Driving)}} \\
\midrule
Method & \multicolumn{3}{c}{Drive 0033 (val, 1.70\,km)} & \multicolumn{3}{c}{Drive 0034 (test, 5.05\,km)} \\
\cmidrule(lr){2-4}\cmidrule(lr){5-7}
 & ATE (m) & RPE$_t$ (m) & RPE$_r$ ($^\circ$) & ATE (m) & RPE$_t$ (m) & RPE$_r$ ($^\circ$) \\
\midrule
\multicolumn{7}{@{}l}{\textit{Classical VIO}} \\
VINS-Fusion & 10.9 & 0.1075 & 0.1948 & 315.5 & 0.3411 & 0.1719 \\
ORB-SLAM3 & 14.8 & 0.1687 & 0.1432 & 76.3 & 0.3060 & 0.5214 \\
\multicolumn{7}{@{}l}{\textit{Learning-based VIO}} \\
\rowcolor{blue!6} PhysVIO (Ours) & \textbf{6.6} & 0.0681 & 0.0965 & \textbf{31.0} & 0.0745 & 0.1171 \\
VINet & 35.5 & 0.2450 & 0.0458 & 57.1 & 0.2253 & 0.0458 \\
INF-VIO & 41.5 & 0.2458 & 0.0458 & 77.1 & 0.2305 & 0.0458 \\
WormVIO & 47.1 & 0.1671 & 0.1833 & 91.8 & 0.1664 & 0.1891 \\
VIFT & 95.1 & \textbf{0.0582} & 0.2349 & 359.4 & \textbf{0.0583} & 0.2235 \\
DeepVIO & 118.5 & 0.5711 & \textbf{0.0047} & 163.3 & 0.5292 & \textbf{0.0049} \\
BotVIO (self-sup.)$^*$ & 26.7 & 0.2146 & 0.0656 & 84.3 & 0.2099 & 0.0687 \\
\midrule
\multicolumn{7}{@{}l}{\textbf{(b) EuRoC MAV (Indoor 6-DoF Aerial Flight)}} \\
\midrule
Method & \multicolumn{3}{c}{MH\_02\_easy} & \multicolumn{3}{c}{MH\_01\_easy} \\
\cmidrule(lr){2-4}\cmidrule(lr){5-7}
 & ATE (m) & RPE$_t$ (m) & RPE$_r$ ($^\circ$) & ATE (m) & RPE$_t$ (m) & RPE$_r$ ($^\circ$) \\
\midrule
\multicolumn{7}{@{}l}{\textit{Classical VIO}} \\
VINS-Fusion & 0.705 & 0.0311 & 0.7617 & 0.336 & 0.0226 & 0.5900 \\
ORB-SLAM3 & 0.917 & 0.0405 & 0.9711 & 0.221 & 0.0229 & 0.5884 \\
\multicolumn{7}{@{}l}{\textit{Learning-based VIO}} \\
\rowcolor{blue!6} PhysVIO (Ours) & \textbf{0.159} & 0.0063 & 0.0065 & \textbf{0.218} & 0.0069 & 0.0080 \\
VINet & 1.434 & 0.0095 & \textbf{0.0047} & 0.962 & 0.0101 & \textbf{0.0072} \\
INF-VIO & 4.309 & 0.0497 & 0.1203 & 4.811 & 0.0453 & 0.1146 \\
WormVIO & 3.872 & 0.0325 & 0.2750 & 3.427 & 0.0319 & 0.2578 \\
VIFT & 2.498 & 0.0160 & 0.1776 & 1.806 & 0.0155 & 0.1776 \\
DeepVIO & 3.611 & 0.0259 & 1.6329 & 4.617 & 0.0243 & 1.5699 \\
BotVIO (self-sup.)$^*$ & 0.588 & \textbf{0.0060} & 0.0065 & 0.579 & \textbf{0.0064} & 0.0080 \\
\bottomrule
\end{tabular*}
\vspace{2pt}
\raggedright\scriptsize $^*$Self-supervised BotVIO uses post-hoc 7-DoF $\mathrm{Sim}(3)$ alignment. Offline ORB-SLAM3 post-run BA on EuRoC reaches 0.052\,m (\texttt{MH\_02\_easy}) and 0.020\,m (\texttt{MH\_01\_easy}). Bold marks the best value per column in each benchmark.
\end{table*}

\begin{table*}[t]
\centering
\scriptsize
\caption{Cross-modality RGB/thermal generalization and low-light robustness on VIVID++ (day-to-night) and M2DGR (urban night).}
\label{tab:multimodal-benchmarks}
\setlength{\tabcolsep}{2.4pt}
\renewcommand{\arraystretch}{0.92}
\begin{tabular*}{\textwidth}{@{\extracolsep{\fill}}llrrrrrr@{}}
\toprule
\multicolumn{8}{@{}l}{\textbf{(a) VIVID++ (Day-to-Night Generalization)}} \\
\midrule
Method & Input & \multicolumn{3}{c}{campus\_evening (val)} & \multicolumn{3}{c}{campus\_night (test)} \\
\cmidrule(lr){3-5}\cmidrule(lr){6-8}
 &  & ATE (m) & RPE$_t$ (m) & RPE$_r$ ($^\circ$) & ATE (m) & RPE$_t$ (m) & RPE$_r$ ($^\circ$) \\
\midrule
VINS-Fusion / ORB-SLAM3 & RGB / thermal & failure & failure & failure & failure & failure & failure \\
\rowcolor{blue!6} PhysVIO (Ours) & RGB & 34.9 & 0.1353 & 0.1146 & 75.6 & 0.1176 & 0.1146 \\
\rowcolor{blue!6}  & thermal & \textbf{30.5} & 0.0919 & 0.2063 & \textbf{43.9} & \textbf{0.0859} & 0.1948 \\
\multirow{2}{*}{VINet} & RGB & 60.7 & 0.1374 & 0.1432 & 135.5 & 0.1181 & 0.1432 \\
 & thermal & 100.2 & 0.1400 & 0.1604 & 87.2 & 0.1198 & 0.1604 \\
\multirow{2}{*}{INF-VIO} & RGB & 173.1 & 0.1410 & 0.1662 & 166.7 & 0.1188 & 0.1604 \\
 & thermal & 102.0 & 0.1342 & 0.1490 & 86.7 & 0.1113 & 0.1490 \\
\multirow{2}{*}{WormVIO} & RGB & 170.9 & 0.0908 & 0.2349 & 210.5 & 0.3928 & 0.3896 \\
 & thermal & 114.3 & 0.1255 & 0.2979 & 101.5 & 0.1148 & 0.2865 \\
\multirow{2}{*}{VIFT} & RGB & 390.2 & \textbf{0.0738} & 0.2349 & 191.1 & 0.1345 & 0.2922 \\
 & thermal & 416.3 & 0.1040 & 0.3151 & 503.0 & 0.1020 & 0.3037 \\
\multirow{2}{*}{DeepVIO} & RGB & 2548.0 & 4.1738 & \textbf{0.0049} & 2003.0 & 3.0406 & \textbf{0.0048} \\
 & thermal & 3315.0 & 3.4162 & 0.0057 & 3274.0 & 3.3729 & 0.0057 \\
\multirow{2}{*}{BotVIO (self-sup.)$^*$} & RGB & 228.5 & 0.1205 & 0.4927 & 226.0 & 0.1176 & 0.4985 \\
 & thermal & 216.2 & 0.1082 & 0.3094 & 214.9 & 0.0963 & 0.3209 \\
\midrule
\multicolumn{8}{@{}l}{\textbf{(b) M2DGR (Low-Contrast Urban-Night Driving)}} \\
\midrule
Method & Input & \multicolumn{3}{c}{street\_08 (val)} & \multicolumn{3}{c}{street\_10 (test)} \\
\cmidrule(lr){3-5}\cmidrule(lr){6-8}
 &  & ATE (m) & RPE$_t$ (m) & RPE$_r$ ($^\circ$) & ATE (m) & RPE$_t$ (m) & RPE$_r$ ($^\circ$) \\
\midrule
VINS-Fusion / ORB-SLAM3 & RGB / thermal & failure & failure & failure & failure & failure & failure \\
\rowcolor{blue!6} PhysVIO (Ours) & RGB & \textbf{8.6} & 0.1236 & 0.1261 & \textbf{12.2} & 0.1983 & 0.2521 \\
\rowcolor{blue!6}  & thermal & 13.8 & 0.1404 & \textbf{0.1203} & 28.3 & 0.1735 & 0.3438 \\
\multirow{2}{*}{VINet} & RGB & 29.7 & 0.0642 & 0.1432 & 89.6 & 0.0658 & 0.1776 \\
 & thermal & 30.5 & 0.0640 & 0.1375 & 70.9 & 0.0657 & 0.1662 \\
\multirow{2}{*}{INF-VIO} & RGB & 34.7 & 0.0614 & 0.1891 & 37.4 & 0.0657 & 0.2235 \\
 & thermal & 52.2 & 0.0612 & 0.2922 & 71.5 & \textbf{0.0655} & 0.4011 \\
\multirow{2}{*}{WormVIO} & RGB & 20.1 & \textbf{0.0430} & 0.3037 & 41.5 & 0.0745 & 0.6704 \\
 & thermal & 34.3 & 0.0502 & 0.3667 & failure & failure & failure \\
\multirow{2}{*}{VIFT} & RGB & 16.8 & 0.0609 & 0.7277 & 50.4 & 0.0707 & 0.8079 \\
 & thermal & 37.5 & 0.0578 & 0.8480 & 76.2 & 0.0730 & 0.9397 \\
\multirow{2}{*}{DeepVIO} & RGB & 28.8 & 0.0582 & 1.1803 & 173.6 & 0.1458 & \textbf{0.0057} \\
 & thermal & 28.6 & 0.0572 & 1.7647 & 178.8 & 0.1417 & \textbf{0.0057} \\
\multirow{2}{*}{BotVIO (self-sup.)$^*$} & RGB & 36.5 & 0.0708 & 0.5157 & 79.7 & 0.0749 & 1.6501 \\
 & thermal & 31.8 & 0.0658 & 0.6646 & 64.5 & 0.0714 & 1.1173 \\
\bottomrule
\end{tabular*}
\vspace{2pt}
\raggedright\scriptsize $^*$Self-supervised BotVIO uses post-hoc 7-DoF $\mathrm{Sim}(3)$ alignment. Both classical baselines (VINS-Fusion, ORB-SLAM3) fail across both RGB and thermal inputs on all four sequences. Bold marks the best value per column in each benchmark.
\end{table*}

\subsection{Ablation of recurrent representation and auxiliary supervision}
\label{sec:memory-ablation}
\begin{table*}[t]
\centering
\footnotesize
\caption{Parameter-matched ablations on KITTI (drives 0033 and 0034): (a) explicit 12-D navigation recurrence vs.\ latent-memory variants, and (b) $2\times2$ factorial pathway ablation isolating posterior-conditioned inference (\textbf{H1}, Switch~A) and physical propagation (\textbf{H2}, Switch~B).}
\label{tab:kitti-ablations}
\setlength{\tabcolsep}{6pt}
\renewcommand{\arraystretch}{0.95}
\begin{tabular*}{\textwidth}{@{\extracolsep{\fill}}l rrr rrr@{}}
\toprule
 & \multicolumn{3}{c}{Drive 0033 (val)} & \multicolumn{3}{c}{2011\_10\_03 drive 0034 (test)} \\
\cmidrule(lr){2-4}\cmidrule(lr){5-7}
Configuration & ATE (m) & RPE$_t$ (m) & RPE$_r$ ($^\circ$) & ATE (m) & RPE$_t$ (m) & RPE$_r$ ($^\circ$) \\
\midrule
\multicolumn{7}{@{}l}{\textbf{(a) Recurrent Representation and Auxiliary Supervision}} \\
\rowcolor{blue!6} full (PhysVIO, Ours) & \textbf{6.55} & 0.0681 & 0.0965 & \textbf{31.02} & 0.0745 & 0.1171 \\
latent & 17.56 & 0.0703 & 0.0481 & 54.13 & 0.0806 & 0.0556 \\
latent\_aux & 13.08 & \textbf{0.0390} & \textbf{0.0453} & 63.27 & \textbf{0.0663} & \textbf{0.0498} \\
\midrule
\multicolumn{7}{@{}l}{\textbf{(b) Navigation-State Pathway Factorial Ablation (Switch~A / Switch~B)}} \\
A0B0 & 61.98 & 0.2035 & \textbf{0.0808} & 247.76 & 0.2226 & 0.0846 \\
A0B1 & 64.00 & 0.2113 & 0.0819 & 167.21 & 0.2187 & 0.0853 \\
A1B0 & 56.61 & 0.2055 & 0.0812 & 159.41 & 0.2171 & \textbf{0.0844} \\
\rowcolor{blue!6} A1B1 (full, PhysVIO) & \textbf{6.55} & \textbf{0.0681} & 0.0965 & \textbf{31.02} & \textbf{0.0745} & 0.1171 \\
\bottomrule
\end{tabular*}
\end{table*}

Having established strong cross-regime trajectory accuracy in Tables~\ref{tab:rgb-benchmarks}--\ref{tab:multimodal-benchmarks}, we next test the central mechanistic claim of Sections~I and~III: whether PhysVIO's long-horizon gains arise from \textit{explicit physical state recurrence and its propagation-coupled supervision} rather than from model capacity or auxiliary state supervision alone. Table~\ref{tab:kitti-ablations}(a) compares the complete explicit-state estimator \textit{full (PhysVIO, Ours)} against two parameter-matched latent-memory alternatives (\textit{latent} and \textit{latent\_aux}). All three configurations retain the shared 384-D temporal GRU and separate velocity/gravity feedback. In \textit{latent}, the 12-D navigation recurrence is replaced by a 32-D GRU state $z_t$: a learned $32\to12$ linear map supplies context to the IMU head, while $z_t$ and the temporal features drive pose correction. In \textit{latent\_aux}, linear readouts from $z_t$ add the same five navigation-state and pose-proposal auxiliary losses (Section~\ref{sec:impl-details}, omitting only the propagation-specific multi-horizon rotation term that requires analytical midpoint propagation) without feeding those readouts back into inference. Auxiliary head parameters are counted within the replacement budget. Mean adjacent-frame RPE uses $\delta=1$ (metres and degrees).

Explicit navigation recurrence delivers clear gains in long-horizon accuracy. On drives 0033 and 0034, \textit{full (PhysVIO, Ours)} achieves ATEs of 6.55\,m and 31.02\,m (matching Table~\ref{tab:rgb-benchmarks}(a)), reducing accumulated position error by 62.7\% and 42.7\% relative to \textit{latent} (17.56\,m and 54.13\,m), and by 49.9\% and 51.0\% relative to \textit{latent\_aux} (13.08\,m and 63.27\,m). Thus, auxiliary supervision on a latent state cannot match the benefit of propagating and conditioning on an explicit physical state.

Local and global accuracy diverge across representations. Adding auxiliary losses to \textit{latent} improves ATE by 25.5\% on 0033 but degrades it by 16.9\% on 0034, even though \textit{latent\_aux} records the lowest single-step RPE$_t$ and RPE$_r$ on both drives. Conversely, \textit{full (PhysVIO, Ours)} attains the lowest ATE despite higher local RPE, illustrating that trajectory-level drift depends on how errors correlate over time rather than on average single-step magnitude alone. Tracing intermediate outputs from the same live forward pass (Table~\ref{tab:stage-diagnostics}(a)) clarifies each stage's role: precision-weighted fusion slashes single-branch ATEs ($71.2$--$2901.6$\,m) to 13.8\,m (0033) and 30.3\,m (0034), and temporal refinement lowers local RPE$_t$ on \textit{both} drives ($0.0761\to0.0700$\,m on 0033; $0.0740\to0.0727$\,m, lowest of all stages, on 0034). On 0033, temporal refinement and navigation correction cut ATE further to 11.2 and 6.6\,m (-52\%), whereas on the 5.05\,km drive 0034 navigation correction restores ATE from 31.8 to 31.0\,m—within 0.7\,m (0.014\% of route length) of the passive $\vect\xi_t^f$ readout, which itself is evaluated inside the active closed loop where temporal GRU features $\vect h_t$ and refined translations $\vect t_t^r$ drive innovation gating and state updates (hence $\vect\xi_t^f$ does not correspond to removing temporal refinement).

\subsection{Ablation of navigation-state pathways}
\label{sec:state-path-ablation}
Showing that explicit state memory outperforms latent recurrence raises a deeper architectural question: \textit{how} must the 12-D posterior be coupled inside each recurrent transition? To directly test hypotheses \textbf{H1} and \textbf{H2} \rev{formulated in Section~II-B and summarized in Table~\ref{tab:related-work-comparison}}, Table~\ref{tab:kitti-ablations}(b) conducts a parameter-matched $2\times2$ factorial ablation over posterior-conditioned inertial inference (Switch~A, testing \textbf{H1}) and in-network analytical propagation with its propagated pose proposal (Switch~B, testing \textbf{H2}) on KITTI drives 0033 and 0034. In A1, the preceding navigation posterior conditions the learned IMU head; in A0, a 12-D context is instead generated from the current 256-D IMU feature alone, with head width adjusted to preserve parameter count. In B1, the state advances via physical inertial propagation, supplying both the predicted state and the propagated pose proposal to the final pose head; in B0, a $101\to64\to18$ MLP jointly replaces physical state propagation and that propagated pose proposal with learned residual state and pose increments before the shared correction heads, with state-head width adjusted accordingly. All four variants retain the 12-D navigation state, temporal GRU, learned integration branch, and velocity/gravity feedback.

Jointly enabling both pathways (\textit{A1B1, full PhysVIO}) achieves the best ATE and RPE$_t$ among the four pathway configurations in Table~\ref{tab:kitti-ablations}(b) on both drives by a wide margin, confirming both \textbf{H1} and \textbf{H2}. Disabling posterior-conditioned inertial inference while keeping analytical propagation intact (A0B1, analogous to open-loop decoupling of the learned network from the explicit state) degrades ATE from 6.55/31.02\,m to 64.00/167.21\,m—so restoring Switch~A reduces ATE by 89.8\% (0033) and 81.4\% (0034), confirming \textbf{H1}. Likewise, jointly replacing analytical state propagation and its propagated pose proposal with a parameter-matched MLP (A1B0) degrades ATE to 56.61/159.41\,m—so restoring Switch~B reduces ATE by 88.4\% (0033) and 80.5\% (0034), confirming \textbf{H2}—while A1B1 also attains the lowest local RPE$_t$ ($0.0681$/$0.0745$\,m). Replacing both pathways (A0B0) pushes ATE to 61.98\,m and 247.76\,m.

The factorial design also reveals strong coupling between the two pathways. Under current-window conditioning (A0), restoring physical propagation and its pose proposal (A0B1 vs.\ A0B0) lowers ATE on 0034 (247.76 to 167.21\,m) but slightly increases it on 0033 (61.98 to 64.00\,m). Neither physical propagation (with its pose proposal) nor state-conditioned inertial inference alone recovers full-model accuracy, because the two pathways interact through the fused pose, temporal context, and navigation pose-correction head. Because B0 jointly replaces physical state prediction and the propagated pose-proposal input, Table~\ref{tab:kitti-ablations}(b) attributes the B1 gain to this coupled physical-propagation pathway rather than separately isolating state transport from the pose-proposal input.

\subsection{Physical consistency of intermediate navigation states}
\label{sec:physical-state-audit}
\begin{table*}[t]
\centering
\footnotesize
\caption{Internal physical-state fidelity audit evaluating closed-loop innovation gating and the anchored navigation configuration on KITTI.}
\label{tab:physical-state-audit}
\setlength{\tabcolsep}{3.0pt}
\renewcommand{\arraystretch}{0.95}
\begin{tabular*}{\textwidth}{@{\extracolsep{\fill}}llrrrrrrr@{}}
\toprule
Drive & Model Variant & ATE (m) & Att.\ RMS ($^\circ$) & $\mathrm{navR}$ ($^\circ$) & $\mathrm{navV}$ (m/s) & $\mathrm{navG}$ ($^\circ$) & $\mathrm{imuG}$ ($^\circ$) & $\max_k |b_{g,k}|$ / $\bar{b}_a$ \\
\midrule
0033 & Raw gyro reference & --- & 1.30 & --- & --- & --- & --- & --- \\
     & w/o gating \& gyro anchoring & 9.73 & --- & 66.60 & 5.50 & 8.42 & --- & saturated \\
     & + closed-loop gating (w/o anchoring) & 40.33 & 8.89 & 5.49 & \textbf{1.95} & \textbf{3.91} & \textbf{4.11} & 3.87\,mrad/s / 0.036\,m/s$^2$ \\
     & \cellcolor{blue!6}PhysVIO (full: + gating + anchoring) & \cellcolor{blue!6}\textbf{6.55} & \cellcolor{blue!6}\textbf{1.06} & \cellcolor{blue!6}\textbf{1.09} & \cellcolor{blue!6}2.33 & \cellcolor{blue!6}3.98 & \cellcolor{blue!6}4.21 & \cellcolor{blue!6}0.66\,mrad/s / 0.035\,m/s$^2$ \\
\addlinespace[2pt]
0034 & Raw gyro reference & --- & 3.73 & --- & --- & --- & --- & --- \\
     & w/o gating \& gyro anchoring & 31.98 & --- & 120.70 & 4.42 & 6.28 & --- & saturated \\
     & + closed-loop gating (w/o anchoring) & 139.72 & 27.09 & 17.91 & \textbf{1.59} & \textbf{3.46} & \textbf{3.58} & 4.38\,mrad/s / 0.041\,m/s$^2$ \\
     & \cellcolor{blue!6}PhysVIO (full: + gating + anchoring) & \cellcolor{blue!6}\textbf{31.02} & \cellcolor{blue!6}\textbf{3.92} & \cellcolor{blue!6}\textbf{6.19} & \cellcolor{blue!6}1.80 & \cellcolor{blue!6}3.50 & \cellcolor{blue!6}3.64 & \cellcolor{blue!6}0.81\,mrad/s / 0.043\,m/s$^2$ \\
\bottomrule
\end{tabular*}
\vspace{2pt}
\raggedright\scriptsize $\mathrm{Att.\ RMS}$: full-sequence global attitude RMS; $\max_k|b_{g,k}|$: peak per-axis gyro-bias magnitude (cap $2.0\,\mathrm{mrad/s}$ full, $5.0\,\mathrm{mrad/s}$ w/o anchoring); $\bar b_a$: mean accel-bias norm. Bold marks the best learned variant.
\end{table*}

\begin{figure*}[!t]
\centering
\includegraphics[width=0.76\textwidth]{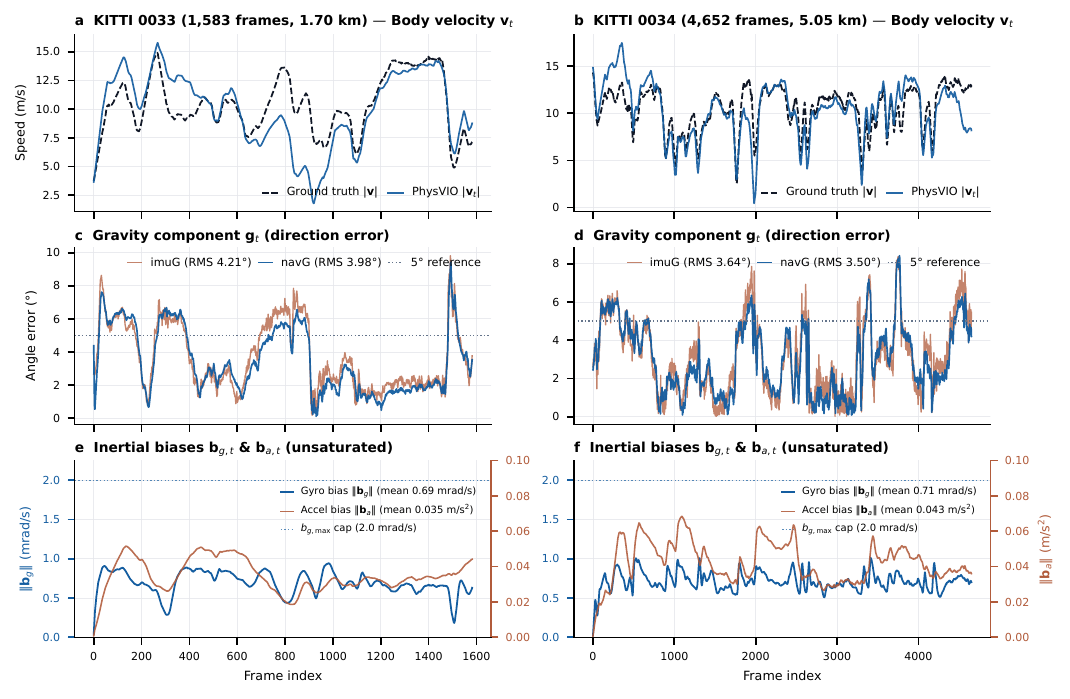}
\caption{Physical fidelity audit of $\vect s_t=[\vect v_t;\vect g_t;\vect b_{g,t};\vect b_{a,t}]$ on KITTI 0033 (left) and 0034 (right). (a, b) Body speed $\|\vect{v}_t\|$ tracks ground truth across 5\,km without monotonic drift. (c, d) Gravity direction error stays within $3.5^\circ$--$4.2^\circ$ RMS (magnitude $9.81\,\mathrm{m/s^2}$ enforced by $\mathcal P_g$). (e, f) Gyroscope bias $\|\vect b_{g,t}\|_2$ ($\max_k|b_{g,k}|\le0.81\,\mathrm{mrad/s}$ vs.\ $2.0\,\mathrm{mrad/s}$ cap) and accelerometer bias $\|\vect b_{a,t}\|_2$ evolve smoothly without saturation.}
\label{fig:physical-state-audit}
\end{figure*}
Because Switch~A and Switch~B operate in closed loop, a natural concern is whether the network achieves low final ATE by allowing internal physical states to drift while compensating across unconstrained output heads. Table~\ref{tab:physical-state-audit} and Fig.~\ref{fig:physical-state-audit} directly audit all four components of $\vect s_t$ across KITTI drives 0033 (1.70\,km) and 0034 (5.05\,km) while evaluating closed-loop innovation gating (Section~\ref{sec:navigation-update}) and the anchored navigation configuration (Section~\ref{sec:fusion-refinement}). Without either mechanism, internal navigation attitude drifts to $66.6^\circ$/$120.7^\circ$ and velocity incurs $4.42$--$5.50$\,m/s error with bias saturation. Adding closed-loop innovation gating alone (\textit{+ closed-loop gating, w/o anchoring}) repairs velocity ($1.95$/$1.59$\,m/s) and gravity direction ($3.91^\circ$/$3.46^\circ$), but unconstrained rotation branches still let final orientation drift to $8.89^\circ$/$27.09^\circ$ and degrade ATE to $40.33$/$139.72$\,m. Combining gating with raw-gyro rotation anchoring (\textit{PhysVIO full}, which also tightens the per-axis gyro-bias cap from $5.0$ to $2.0\,\mathrm{mrad/s}$) locks global attitude close to raw gyroscope integration ($1.06^\circ$ vs.\ $1.30^\circ$ on 0033; $3.92^\circ$ vs.\ $3.73^\circ$ on 0034) and keeps internal $\mathrm{navR}$ at $1.09^\circ$/$6.19^\circ$ while preserving velocity ($2.33$/$1.80$\,m/s) and gravity direction ($3.98^\circ$/$3.50^\circ$; magnitude $9.81\,\mathrm{m/s^2}$ is enforced architecturally by $\mathcal P_g$), yielding the lowest ATE ($6.55$/$31.02$\,m); notably, $\max_k|b_{g,k}|$ stays at 33\%--40\% of its tighter cap versus 77\%--88\% without anchoring, indicating that the estimated biases remain well within the imposed bounds rather than persistently saturating at the clipping limits.

Decomposing attitude and velocity-vector errors over distance further clarifies these metrics: on the 5.05\,km drive 0034, PhysVIO bounds heading (yaw) RMS to $0.77^\circ$ (flat at $0.73^\circ$--$0.81^\circ$ across all five 1\,km bins, versus $1.41^\circ$ growing to $2.04^\circ$ for raw gyroscope integration), whereas the $3.92^\circ$ total attitude RMS is dominated by pitch ($3.12^\circ$) and roll ($2.25^\circ$) tracking the raw gyroscope ($2.80^\circ$/$2.04^\circ$). Similarly, lateral and vertical body-frame velocity RMSEs remain $0.10$--$0.16$\,m/s, forward velocity RMSE is $2.33$/$1.78$\,m/s (overall 3D RMSE $2.33$/$1.80$\,m/s), and segment-wise RMSE on 0034 shows no monotonic growth across halves ($1.95$ vs.\ $1.63$\,m/s). Estimated biases remain smoothly unsaturated ($\max|b_g|\le0.81\,\mathrm{mrad/s}$, 33--40\% of the cap; mean $\|\vect b_a\|=0.035$--$0.043\,\mathrm{m/s^2}$); however, non-saturation alone does not establish ground-truth online bias calibration: injecting synthetic constant ($+0.5/+1.0\,\mathrm{mrad/s}$) or ramp yaw-gyro offsets on 0033 without retraining shifts $\vect b_g$ by $<10^{-3}\,\mathrm{mrad/s}$ while ATE rises smoothly from $6.55$ to $13.34$/$24.67$\,m ($10.96$\,m ramp). Full-model replay (Table~\ref{tab:stage-diagnostics}(b)) also verifies active, nonzero $\mathrm{SO}(3)$ updates on $>98.7\%$ of frames at both refinement stages, staying strictly within $7.0\%$--$8.2\%$ and $5.1\%$--$6.9\%$ of the analytical bounds of Eqs.~\eqref{eq:temporal-refinement} and~\eqref{eq:nav-correction}.
\begin{table*}[t]
\centering
\scriptsize
\caption{Internal stage-by-stage diagnostics of the complete PhysVIO model on held-out KITTI drives 0033 and 0034: (a) independently accumulated branch outputs and successive pose updates from a single forward pass; (b) stage-to-stage bounded $\mathrm{SO}(3)$ rotation changes $\theta=\|\operatorname{Log}(R_A^\top R_B)\|$ ($^\circ$) confirming active refinement strictly within Eqs.~\eqref{eq:temporal-refinement} and~\eqref{eq:nav-correction}.}
\label{tab:stage-diagnostics}
\setlength{\tabcolsep}{3pt}
\renewcommand{\arraystretch}{0.92}
\begin{tabular*}{\textwidth}{@{\extracolsep{\fill}}lrrrrrr@{}}
\toprule
\multicolumn{7}{@{}l}{\textbf{(a) Branch Outputs and Successive Pose Updates (Single Forward Pass)}} \\
\midrule
Output stage & \multicolumn{3}{c}{Drive 0033 (val)} & \multicolumn{3}{c}{Drive 0034 (test)} \\
\cmidrule(lr){2-4}\cmidrule(lr){5-7}
 & ATE (m) & RPE$_t$ (m) & RPE$_r$ ($^\circ$) & ATE (m) & RPE$_t$ (m) & RPE$_r$ ($^\circ$) \\
\midrule
$\vect\xi_t^{\rm phys}$ (Path~A physics integration) & 374.0 & 1.07 & 0.0965 & 631.1 & 1.08 & 0.1171 \\
$\vect\xi_t^{\rm vis}$ (visual branch) & 71.2 & 0.0904 & 0.1289 & 451.2 & 0.0939 & 0.1369 \\
$\vect\xi_t^{\rm imu}$ (Path~B learned IMU) & 989.8 & 0.275 & 0.6933 & 2901.6 & 0.226 & 0.6532 \\
\addlinespace[1.5pt]
$\vect\xi_t^{f}$ (precision-weighted fusion) & 13.8 & 0.0761 & 0.0965 & \textbf{30.3} & 0.0740 & 0.1171 \\
$\vect\xi_t^{r}$ (bounded temporal refinement) & 11.2 & 0.0700 & 0.0965 & 31.8 & \textbf{0.0727} & 0.1171 \\
\rowcolor{blue!6} $\hat{\vect\xi}_t$ (final navigation-corrected output) & \textbf{6.6} & \textbf{0.0681} & \textbf{0.0965} & 31.0 & 0.0745 & \textbf{0.1171} \\
\midrule
\multicolumn{7}{@{}l}{\textbf{(b) Stage-to-Stage Bounded $\mathrm{SO}(3)$ Rotation Refinement Verification ($^\circ$)}} \\
\midrule
Drive / Stage pair & Mean ($^\circ$) & RMS ($^\circ$) & Median ($^\circ$) & P95 ($^\circ$) & Max ($^\circ$) & Active ($>10^{-6}$\,rad) \\
\midrule
0033: $R_t^{\rm imu}\to R_t^r$ (Eq.~\eqref{eq:temporal-refinement}, cap $0.0180^\circ$) & 0.000664 & 0.000718 & 0.000697 & 0.001039 & 0.001262 & 99.2\% \\
0033: $R_t^r\to\hat R_t$ (Eq.~\eqref{eq:nav-correction}, cap $0.0397^\circ$) & 0.001218 & 0.001297 & 0.001384 & 0.001749 & 0.002020 & 100.0\% \\
0034: $R_t^{\rm imu}\to R_t^r$ (Eq.~\eqref{eq:temporal-refinement}, cap $0.0183^\circ$) & 0.000665 & 0.000728 & 0.000709 & 0.001093 & 0.001500 & 98.7\% \\
0034: $R_t^r\to\hat R_t$ (Eq.~\eqref{eq:nav-correction}, cap $0.0397^\circ$) & 0.001317 & 0.001379 & 0.001352 & 0.001981 & 0.002758 & 100.0\% \\
\bottomrule
\end{tabular*}
\vspace{2pt}
\raggedright\scriptsize In (b), $R_t^{\rm imu}=R_t^f$ up to FP32 roundoff ($\le 9.3\times 10^{-7}\,^\circ$); caps follow $\Omega_{\max}\max\Delta T$ and $\sqrt{3}\,l_\theta$.
\end{table*}

\subsection{Relative translation weighting}
We next examine the second limitation highlighted in Section~I—visual dominance and weak inertial participation in conventional neural VIO—by inspecting how PhysVIO's precision-weighted translation fusion (Eq.~\eqref{eq:heterogeneous-fusion}) balances the two modalities across sensing regimes. Table~\ref{tab:modality-contribution} summarizes the learned relative translation weights $w_{t,j}^{\rm vis}/(w_{t,j}^{\rm vis}+w_{t,j}^{\rm imu}+\epsilon)$ (and complementary inertial weights) of the final PhysVIO model, which mix normalized visual and inertial translations prior to temporal and navigation refinement. On daylight KITTI drive 0034, the closed-loop anchored estimator assigns a balanced 60\% visual and 40\% inertial share, closely matching daylight EuRoC (54\%/46\%) and VIVID++ evening RGB (62\%/38\%). On VIVID++, the RGB visual share drops sharply from 62\% in the evening to 19\% at night as visual contrast degrades, shifting reliance onto the inertial branch. By contrast, thermal imagery maintains stable visual weighting across evening (40\%) and night (48\%), consistent with its stronger night-time trajectory accuracy. On M2DGR \texttt{street\_10}, the estimator assigns 23\% (RGB) and 15\% (thermal) weight to vision and 77\%/85\% to the inertial branch. These statistics show that the adaptive weighting stage modulates sensor trust in response to modality and scene conditions before feeding the fused estimate into the recurrent state updates.

\subsection{Controlled IMU and visual degradation robustness}
While Table~\ref{tab:modality-contribution} demonstrates active inertial participation under natural illumination shifts, a stronger test of genuine sensor coupling is how the fixed estimator behaves when either modality is deliberately corrupted without retraining. Table~\ref{tab:kitti-imu-noise} evaluates the fixed PhysVIO estimator alongside causal online ORB-SLAM3 (loop closure disabled) on KITTI drive 0033 under escalating IMU white noise and severe visual degradation. Under IMU noise, PhysVIO degrades smoothly and monotonically from a clean ATE of 6.55\,m to 7.02\,m (heavy), 7.73\,m (very heavy), and 10.80\,m ($\Delta$ATE $+4.24$\,m) at the extreme setting ($\sigma_a=0.50\,\mathrm{m/s^2}$, $\sigma_\omega=0.0250\,\mathrm{rad/s}$), with nearly invariant RPE$_t$ ($0.0681\to0.0680$\,m) and mild RPE$_r$ growth ($0.0965^\circ\to0.1203^\circ$); by contrast, ORB-SLAM3 degrades from 14.84\,m (99.9\% coverage, 1,592/1,593 frames) to 72.68\,m partial ATE (RPE$_t$ reaching 0.4172\,m) even over its 96.2\% valid-pose subset (1,532/1,593 frames) at the extreme noise level, whereas PhysVIO maintains 100\% tracking across all 1,583 valid synchronized IMU--image intervals (excluding 10 boundary frames without full IMU-window coverage; ORB-SLAM3 runs on all 1,593 raw image intervals) at 10.80\,m ATE. Under visual degradation, ORB-SLAM3 loses feature tracking under Gaussian blur ($\sigma=3.0$; 25.9\% valid coverage, 226.4\,m partial ATE) and fails at the first periodic camera blackout (frame 50). Conversely, PhysVIO maintains 100\% continuous tracking with unchanged rotational RPE ($0.0965^\circ$) across blur (23.91\,m ATE) and periodic 0.5\,s / 1.0\,s full-frame blackouts (19.90\,m and 36.89\,m ATE), demonstrating the resilience of explicit inertial state recurrence and raw-gyro rotation anchoring when visual cues momentarily vanish. Notably, the complementary behavior between parts~(a) and~(b) follows directly from physics: under zero-mean i.i.d.\ IMU white noise with clean daylight imagery, double-integrating even $\sigma_a=0.50\,\mathrm{m/s^2}$ over a $0.1$\,s interval induces sub-millimetre single-step displacement noise ($\approx 0.9$\,mm) that is negligible relative to the visually anchored 6.8\,cm translation baseline—so RPE$_t$ remains flat while gyro random walk drives RPE$_r$ and long-horizon ATE—whereas under visual degradation with clean IMU, gyro anchoring keeps RPE$_r$ invariant while RPE$_t$ rises as translation relies on inertial propagation.

% Let the following tables and discussion fill the remaining columns;
% a clearpage here leaves the preceding two-column page mostly empty.
\begin{table}[t]
\centering
\footnotesize
\caption{Adaptive visual--inertial translation weighting across daylight, night-time, and thermal regimes.}
\label{tab:modality-contribution}
\setlength{\tabcolsep}{5.5pt}
\renewcommand{\arraystretch}{0.95}
\begin{tabular*}{\columnwidth}{@{\extracolsep{\fill}}lllrr@{}}
\toprule
Dataset & Input & Sequence & Visual (\%) & IMU (\%) \\
\midrule
KITTI & RGB & 0034 & 60 & 40 \\
\addlinespace[1.5pt]
EuRoC & RGB & MH\_02/01\_easy & 54 & 46 \\
\addlinespace[1.5pt]
VIVID++ & thermal & campus\_evening & 40 & 60 \\
        & thermal & campus\_night   & 48 & 52 \\
        & RGB     & campus\_evening & 62 & 38 \\
        & RGB     & campus\_night   & 19 & 81 \\
\addlinespace[1.5pt]
M2DGR & thermal & street\_10 & 15 & 85 \\
      & RGB     & street\_10 & 23 & 77 \\
\bottomrule
\end{tabular*}
\end{table}

\begin{table*}[!t]
\centering
\footnotesize
\caption{Robustness to controlled IMU white noise, visual blur, and periodic camera blackouts on KITTI 0033 without retraining.}
\label{tab:kitti-imu-noise}
\setlength{\tabcolsep}{4pt}
\renewcommand{\arraystretch}{0.95}
\begin{tabular*}{\textwidth}{@{\extracolsep{\fill}}ll rrr rrr@{}}
\toprule
 & & \multicolumn{3}{c}{PhysVIO (Ours, 100\% coverage)} & \multicolumn{3}{c}{ORB-SLAM3 (causal online)} \\
\cmidrule(lr){3-5}\cmidrule(lr){6-8}
Perturbation & Level / Setting & ATE (m) & $\mathrm{RPE}_t$ (m) & $\mathrm{RPE}_r$ ($^\circ$) & ATE (m) & $\mathrm{RPE}_t$ (m) & $\mathrm{RPE}_r$ ($^\circ$) \\
\midrule
\multicolumn{8}{@{}l}{\textit{(a) Controlled IMU white-noise degradation ($\sigma_a$ in $\mathrm{m/s^2}$, $\sigma_\omega$ in $\mathrm{rad/s}$)}} \\
Clean & $(0,\ 0)$ & \textbf{6.55} & \textbf{0.0681} & \textbf{0.0965} & 14.84 & 0.1687 & 0.1432 \\
Light & $(0.02,\ 0.0010)$ & \textbf{6.58} & \textbf{0.0681} & \textbf{0.0965} & 18.36 & 0.2500 & 0.1547 \\
Medium & $(0.05,\ 0.0025)$ & \textbf{6.75} & \textbf{0.0681} & \textbf{0.0965} & 15.43 & 0.2020 & 0.1547 \\
Heavy & $(0.10,\ 0.0050)$ & \textbf{7.02} & \textbf{0.0681} & \textbf{0.0965} & 20.04 & 0.2293 & 0.1547 \\
Very heavy & $(0.20,\ 0.0100)$ & \textbf{7.73} & \textbf{0.0680} & \textbf{0.1031} & 17.42 & 0.2421 & 0.1604 \\
Extreme & $(0.50,\ 0.0250)$ & \textbf{10.80} & \textbf{0.0680} & \textbf{0.1203} & 72.68$^*$ & 0.4172$^*$ & 0.4698$^*$ \\
\midrule
\multicolumn{8}{@{}l}{\textit{(b) Controlled visual degradation and periodic camera blackout}} \\
Gaussian blur & $\sigma=3.0$ (all frames) & \textbf{23.91} & \textbf{0.0913} & \textbf{0.0965} & Fail$^\dagger$ & --- & --- \\
Short blackout (0.5\,s) & 5 black frames / 100 & \textbf{19.90} & \textbf{0.1148} & \textbf{0.0965} & Fail$^\ddagger$ & --- & --- \\
Long blackout (1.0\,s) & 10 black frames / 100 & \textbf{36.89} & \textbf{0.1613} & \textbf{0.0965} & Fail$^\ddagger$ & --- & --- \\
\bottomrule
\end{tabular*}
\vspace{2pt}
\raggedright\scriptsize PhysVIO runs on all 1,583 valid synchronized IMU--image intervals (excluding 10 boundary frames without full IMU-window coverage); ORB-SLAM3 runs on all 1,593 raw image intervals. $^*$Partial coverage (96.2\%, 1,532/1,593). $^\dagger$Tracking loss (25.9\%, 412/1,593; 226.4\,m partial ATE). $^\ddagger$Tracking loss at first blackout (frame 50, 3.1\%).
\end{table*}

\subsection{Held-out road-sequence evaluation on \rev{CS-VIO}}
\label{sec:changsha}
\begin{figure*}[!t]
\centering
\newlength{\xiangvioPanelHeight}
\setlength{\xiangvioPanelHeight}{0.37\textwidth}
\begin{minipage}[t]{0.435\textwidth}
\vspace{0pt}
\centering
{\small (a) Vehicle-mounted acquisition platform\par}
\vspace{2pt}
\includegraphics[height=\xiangvioPanelHeight]{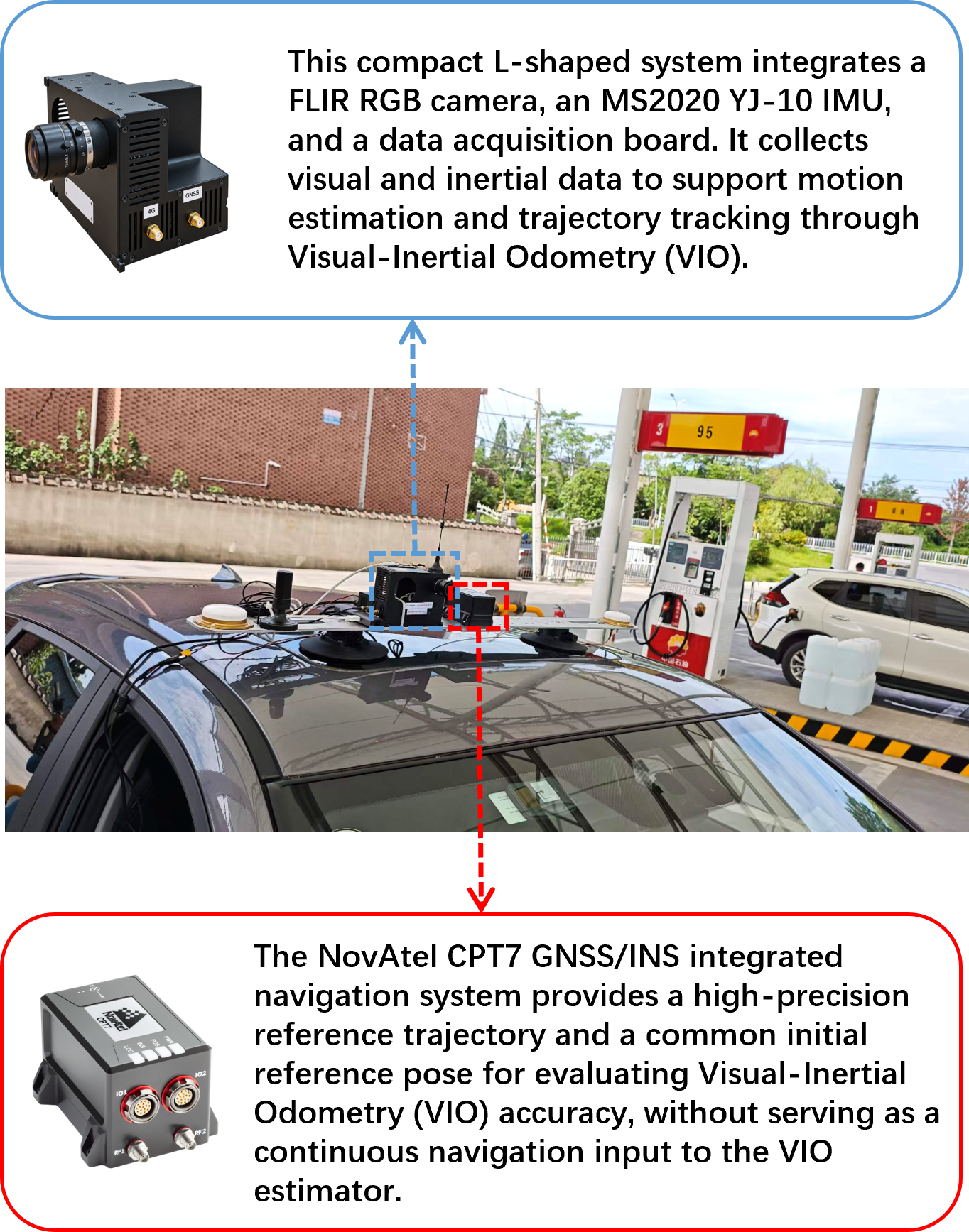}
\end{minipage}\hfill
\begin{minipage}[t]{0.55\textwidth}
\vspace{0pt}
\centering
{\small (b) Fixed-reference \rev{CS-VIO-01} trajectory\par}
\vspace{2pt}
\includegraphics[height=\xiangvioPanelHeight]{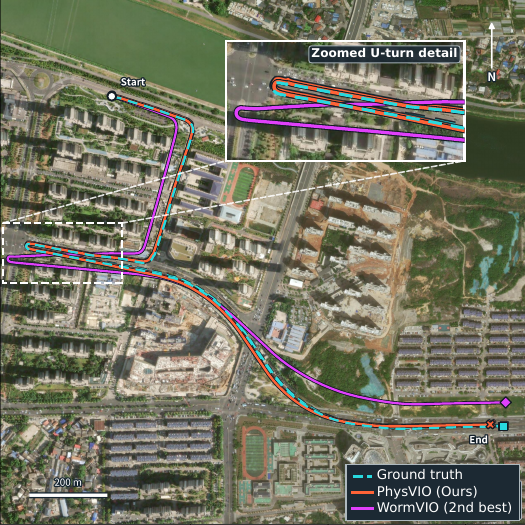}
\end{minipage}
\caption{\rev{CS-VIO} platform and held-out \rev{CS-VIO-01} route. (a) Vehicle rig (FLIR camera, MS2020 YJ-10 IMU, NovAtel CPT7 GNSS/INS). (b) Unaligned trajectories of PhysVIO (orange), WormVIO (magenta), and CPT7 ground truth (dashed cyan) over 2.316\,km; the inset magnifies the hairpin U-turn ($\approx$2.4\,m vs.\ $\approx$57\,m lateral drift). Full metrics in Table~\ref{tab:changsha-road}. Satellite imagery: Esri, Vantor, Earthstar Geographics, and the GIS User Community.}
\label{fig:changsha-satellite}
\end{figure*}

Moving beyond controlled synthetic perturbations to uncurated real-world driving, we collected the \rev{CS-VIO} dataset on \ifanonymous public city streets\else public city streets in Changsha, China\fi, using a vehicle-mounted FLIR BFS-U3-13Y3C-C camera, MS2020 YJ-10 IMU, and NovAtel CPT7 GNSS/INS reference (Fig.~\ref{fig:changsha-satellite}). Unlike curated benchmarks, \rev{CS-VIO} captures dense multi-lane traffic, moving vehicles and pedestrians, stop-and-go intersections, abrupt speed changes, a tight hairpin U-turn, and strong illumination transitions—breaking static-scene rigidity and amplifying scale/yaw drift. Three local sequences (64,086 images over $\approx$20.05\,km; 32,041 stride-2 intervals) form the training split, while the strictly disjoint held-out \rev{CS-VIO-01} test segment spans 9,000 images over 2.316\,km and 449.96\,s (4,500 sampled poses).

Under the same unified protocol used across public benchmarks, all supervised learned methods start from the shared initial pose and are evaluated directly in the fixed geographic frame without post-hoc alignment or scaling. Self-supervised BotVIO is trained on \rev{CS-VIO} under its native unsupervised objective (from official pretrained weights, without pose supervision) and evaluated with 7-DoF $\mathrm{Sim}(3)$ alignment ($^*$ in Table~\ref{tab:changsha-road}). We report 3D, horizontal, and vertical position RMSE, endpoint error, and mean adjacent-pose RPE$_t$ / RPE$_r$ ($^\circ$) at $\approx$0.1\,s intervals.

\begin{table*}[!t]
\centering
\footnotesize
\caption{Real-world dynamic urban driving generalization and 3D ATE distribution on the self-collected CS-VIO-01 road sequence (2.316\,km).}
\label{tab:changsha-road}
\setlength{\tabcolsep}{2.5pt}
\renewcommand{\arraystretch}{0.95}
\begin{tabular*}{\textwidth}{@{\extracolsep{\fill}}lrrrrrrrr@{}}
\toprule
Method & \multicolumn{3}{c}{Position RMSE (m)} & \multicolumn{2}{c}{3D ATE Dist.\ (m)} & Endpoint (m) & RPE$_t$ (m) & RPE$_r$ ($^\circ$) \\
\cmidrule(lr){2-4}\cmidrule(lr){5-6}
 & 3D & Horiz. & Vert. & Median & P95 & & & \\
\midrule
\multicolumn{9}{@{}l}{\textit{Classical VIO (native valid-pair diagnostics)}} \\
VINS-Fusion & N/A & N/A & N/A & N/A & N/A & N/A & 51.0551$^\dagger$ & 0.66266$^\dagger$ \\
ORB-SLAM3 & N/A & N/A & N/A & N/A & N/A & N/A & 2.1620$^\dagger$ & 0.17519$^\dagger$ \\
\midrule
\multicolumn{9}{@{}l}{\textit{Learning-based VIO (common full sequence)}} \\
\rowcolor{blue!6} PhysVIO (Ours) & \textbf{9.41} & \textbf{9.15} & \textbf{2.21} & \textbf{2.93} & \textbf{27.89} & \textbf{34.84} & \textbf{0.0219} & \textbf{0.02607} \\
WormVIO & 50.75 & 47.42 & 18.08 & 51.41 & 70.26 & 71.18 & 0.0637 & 0.06393 \\
BotVIO (self-sup.)$^*$ & 88.50 & 85.21 & 23.90 & 79.73 & 146.68 & 142.52 & 0.7932 & 0.21693 \\
DeepVIO & 105.10 & 94.56 & 45.87 & 71.49 & 250.87 & 313.91 & 0.0282 & 0.06365 \\
VINet & 301.47 & 297.16 & 50.78 & 254.33 & 578.19 & 665.71 & 0.2268 & 0.08051 \\
VIFT & 352.96 & 247.27 & 251.86 & 354.03 & 485.41 & 409.74 & 0.1712 & 0.18980 \\
INF-VIO & 357.95 & 313.61 & 172.58 & 271.29 & 763.87 & 955.20 & 0.3615 & 0.48681 \\
\bottomrule
\end{tabular*}
\vspace{2pt}
\raggedright\scriptsize $^*$Self-supervised BotVIO uses 7-DoF $\mathrm{Sim}(3)$ alignment. $^\dagger$Classical RPEs cover valid adjacent pairs only; N/A denotes delayed initialization. Bold marks the best complete learned result.
\end{table*}

As summarized in Table~\ref{tab:changsha-road}, the high-dynamic urban street environment exposes severe failure modes in competing learned baselines: stateless or latent-memory models (VINet, INF-VIO, VIFT, DeepVIO) accumulate 105--358\,m of 3D drift as dynamic foreground traffic corrupts visual motion cues and errors compound over intersections and turns, while native self-supervised BotVIO suffers from photometric-consistency violations induced by moving vehicles and pedestrians, yielding 88.50\,m 3D RMSE even after 7-DoF $\mathrm{Sim}(3)$ scale and pose alignment. The strongest competing baseline on \rev{CS-VIO-01} is WormVIO at 50.75\,m 3D RMSE (47.42\,m horizontal, 18.08\,m vertical, 71.18\,m endpoint error). By contrast, PhysVIO's explicit closed-loop navigation dynamics, adaptive visual--inertial weighting, and raw-gyroscope rotation anchoring decouple inertial state evolution from dynamic visual clutter, achieving the best performance across \textit{every} metric: 9.41\,m 3D RMSE, 9.15\,m horizontal RMSE, 2.21\,m vertical RMSE, 34.84\,m endpoint error, 0.0219\,m RPE$_t$, and 0.02607$^\circ$ RPE$_r$—cutting 3D RMSE by 81.5\% relative to WormVIO and by 89.4\% relative to $\mathrm{Sim}(3)$-aligned self-supervised BotVIO. Figure~\ref{fig:changsha-satellite}(b) visually contrasts PhysVIO (Ours) against WormVIO along the 2.316\,km urban route and in the zoomed hairpin U-turn inset, where PhysVIO achieves a 2.93\,m median 3D ATE—$17.5\times$ lower than WormVIO's 51.41\,m.

We also evaluated VINS-Fusion and ORB-SLAM3 in monocular--inertial mode with loop closure disabled over all 4,500 sampled frames. Both classical estimators struggled with the dynamic street traffic and variable urban motion, experiencing delayed initialization (first valid poses at 22.90\,s and 25.49\,s) and incomplete tracking coverage (94.9\% and 90.6\% valid timestamps), with VINS-Fusion diverging late in the sequence and ORB-SLAM3 losing tracking before the end. Because neither produced an initial pose at the common reference frame and post-hoc alignment is disallowed, full-sequence absolute errors are reported as N/A, while their adjacent valid-pair RPEs are listed for reference.

\subsection{Model size, throughput, and lightweight edge deployment}
\label{sec:efficiency}
\begin{table*}[!t]
\centering
\caption{Model parameter footprint and FP32 real-time inference speed on desktop (RTX 3090) and embedded edge (30\,W Jetson AGX Orin) platforms.}
\label{tab:network-efficiency}
\footnotesize
\setlength{\tabcolsep}{4pt}
\renewcommand{\arraystretch}{0.95}
\begin{tabular*}{\textwidth}{@{\extracolsep{\fill}}lcrrrrrr@{}}
\toprule
 & & & & \multicolumn{1}{c}{RTX 3090 (FP32)} & \multicolumn{3}{c}{Jetson AGX Orin (30\,W, FP32)} \\
\cmidrule(lr){5-5}\cmidrule(lr){6-8}
Method & Input (H$\times$W) & Parameters & Params (M) & FPS & Mean (ms) & P95 (ms) & FPS \\
\midrule
PhysVIO (Ours, before Graph) & 192$\times$640 & 6,172,309 & 6.17 & 51.23 & 68.06 & 68.36 & 14.69 \\
\rowcolor{blue!6} PhysVIO (Ours, CUDA Graph) & 192$\times$640 & 6,172,309 & \textbf{6.17} & 376.05 & 16.80 & 17.12 & 59.52 \\
BotVIO (self-sup.) & 192$\times$640 & 7,241,108 & 7.24 & 109.83 & 28.97 & 29.39 & 34.52 \\
DeepVIO & 360$\times$720 & 7,745,920 & 7.75 & 255.28 & 28.85 & 29.35 & 34.66 \\
VINet & 192$\times$640 & 14,793,942 & 14.79 & 494.36 & 11.92 & 12.14 & 83.89 \\
INF-VIO & 192$\times$640 & 15,499,862 & 15.50 & 467.64 & 12.40 & 12.71 & 80.64 \\
VIFT & 256$\times$512 & 35,663,814 & 35.66 & 184.06 & 29.60 & 30.63 & 33.78 \\
WormVIO & 256$\times$512 & 48,396,112 & 48.40 & 298.16 & 27.64 & 27.87 & 36.18 \\
\bottomrule
\end{tabular*}
\end{table*}

Finally, Section~I argued that offloading $\mathrm{SO}(3)$ transport and inertial integration to explicit physical recurrence should reduce neural capacity requirements and enable practical onboard deployment. Table~\ref{tab:network-efficiency} verifies this systems-level advantage by comparing active parameter counts and steady-state FP32 throughput across both a desktop workstation and a power-constrained embedded computer (protocol in Section~\ref{sec:impl-details}). PhysVIO uses 6,172,309 active parameters (6.17\,M; 24.69\,MB in FP32)—the smallest footprint among all compared learned VIO baselines. On an RTX 3090, standard PyTorch execution averages 19.52\,ms/update (P95: 20.77\,ms; 51.23 updates/s), while CUDA Graph capture cuts latency to 2.66\,ms (P95: 2.84\,ms; 376.05 updates/s, $7.34\times$ speedup). On an embedded NVIDIA Jetson AGX Orin operating in 30\,W low-power mode (\texttt{MODE\_30W}), CUDA Graph reduces PhysVIO latency from 68.06\,ms to 16.80\,ms (P95: 17.12\,ms; 59.52 updates/s, $4.05\times$ speedup) in pure FP32 without quantization or pruning—outperforming recurrent/transformer baselines (BotVIO, DeepVIO, VIFT, WormVIO at 33.78--36.18 updates/s with $1.17\times$--$7.84\times$ more parameters) by $1.65\times$--$1.76\times$. Local single-pair convolutional baselines VINet and INF-VIO (profiled without recurrent state carryover) run at 83.89 and 80.64 updates/s but require $2.4\times$--$2.5\times$ more parameters and incur substantially higher trajectory drift.

\section{Discussion}
Elevating velocity, gravity, and inertial biases to explicit recurrent variables gives motion history a concrete physical role in both inertial inference and state evolution. Rather than forcing an opaque hidden vector to reconstruct $\mathrm{SO}(3)$ transport and integration from pose supervision alone, PhysVIO couples midpoint physical propagation with closed-loop velocity/gravity innovation gates and raw-gyroscope rotation anchoring. Separating raw gyroscope preintegration ($R_t^{\rm imu}$) and Path~A feedback ($\vect{u}_t,\vect{q}_t$) from $\vect{s}_t$ enforces a clean timescale separation: anchoring orientation to raw gyro measurements suppresses multi-branch rotation cancellation and long-horizon yaw drift, while $\vect{b}_g$ tracks slow inter-interval drift and isolated Path~A feedback shields $\vect{s}_t$ from transient integration noise.

The ablations and internal audits confirm that these mechanisms act synergistically. Explicit navigation recurrence cuts KITTI ATE by 42.7--62.7\% over \textit{latent} and 49.9--51.0\% over \textit{latent\_aux} (Table~\ref{tab:kitti-ablations}(a)), even though \textit{latent\_aux} achieves lower single-step RPE—underscoring that long-horizon drift is governed by temporal error correlation rather than single-step regression error alone. Disabling either posterior-conditioned inertial inference (\textbf{H1}) or analytical propagation (\textbf{H2}) increases ATE by over 80\% (Table~\ref{tab:kitti-ablations}(b)), while internal state audits (Table~\ref{tab:physical-state-audit}, Fig.~\ref{fig:physical-state-audit}) confirm that gating bounds velocity ($1.80$--$2.33$\,m/s) and gravity ($3.50^\circ$--$3.98^\circ$ RMS) while raw-gyro anchoring keeps yaw RMS within $0.77^\circ$--$0.83^\circ$ across 5\,km. Because $\vect b_g$ is regularized without ground-truth bias supervision or synthetic step-bias augmentation, its non-saturation reflects stable bounded evolution rather than online calibration of large unmodeled step biases—an important direction for future work.

Finally, PhysVIO provides a compact, constant-memory streaming interface (6.17\,M parameters; 2.66\,ms on RTX 3090 and 16.80\,ms on 30\,W Jetson AGX Orin in FP32). While end-to-end robotic deployment additionally incurs sensor I/O, preprocessing, and host-to-device transfer overhead outside our network-only timing scope, the small compute footprint and consistent accuracy across driving, aerial, RGB/thermal, noise-degraded, and dynamic urban (\rev{CS-VIO}) regimes make explicit physics-coupled recurrence well suited for onboard navigation. Note that BotVIO \cite{weiBotvioRepository} differs in training objective, motion modules, and $\mathrm{Sim}(3)$ evaluation protocol; the reported numbers characterize each complete system under its respective protocol.

\section{Conclusion}
We introduced PhysVIO, a compact recurrent visual--inertial odometry estimator that embeds explicit 12-D navigation dynamics directly inside every recurrent transition. Controlled KITTI ablations confirm that explicit physical state recurrence—jointly combining posterior-conditioned inertial inference and analytical midpoint propagation—substantially lowers long-horizon drift over parameter-matched latent-memory alternatives. Across ground-driving, aerial, RGB/thermal, degradation stress-test, and dynamic urban (\rev{CS-VIO}) benchmarks, PhysVIO delivers state-of-the-art accuracy and real-time embedded FP32 throughput (376.05 updates/s on RTX 3090; 59.52 updates/s on 30\,W Jetson AGX Orin), establishing physics-coupled explicit recurrence as a principled foundation for learned VIO.

\enlargethispage{2\baselineskip}
\section*{Data and Code Availability}
Upon acceptance, we will publicly release the training, inference, and evaluation code, model configurations, trained weights, and our self-collected \rev{CS-VIO} urban driving dataset to support full reproducibility. Public benchmark datasets remain available through their original providers under the applicable terms of use.

% Reference list (let IEEEtran flow naturally without forced mid-list breaks).
\bibliographystyle{IEEEtran}
\begingroup
\emergencystretch=1em
\setlength{\IEEEbibitemsep}{0pt}
\bibliography{references}
\endgroup

\end{document}